\pdfoutput=1
\documentclass[10pt,twocolumn,letterpaper]{article}

\usepackage[pagenumbers]{cvpr}

\input{preamble}

\definecolor{cvprblue}{rgb}{0.21,0.49,0.74}
\usepackage[pagebackref,breaklinks,colorlinks,allcolors=cvprblue]{hyperref}

\title{AHa-3D: 3D-Based Feedback and Refinement Loop for Agentic Real2Sim}

\author{%
Congrong Xu\textsuperscript{*}\qquad
Siyuan Bian\textsuperscript{*}\qquad
Jun Gao\\
University of Michigan, Ann Arbor\\
{\small \textsuperscript{*}Equal contribution}
}

\begin{document}
\twocolumn[{%
\renewcommand\twocolumn[1][]{#1}%
\maketitle
\vspace{-1.2em}
\begin{center}
\captionsetup{type=figure}
\includegraphics[width=\textwidth]{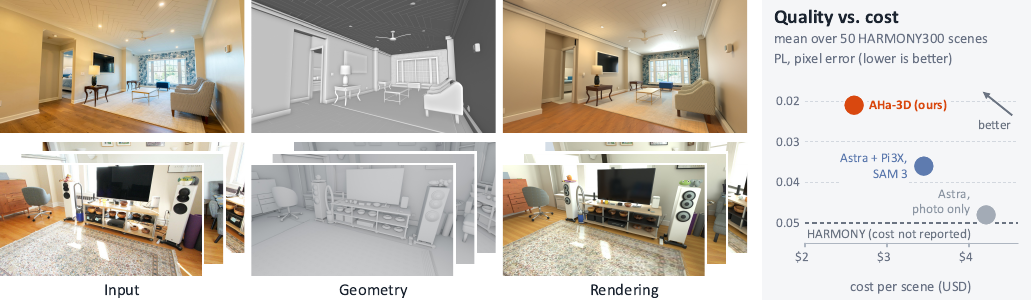}
\vspace{-7mm}
\captionof{figure}{\textbf{Better Real2Sim scenes from GPT-6 Astra at a lower cost.}
Left: from a photo (top) or a video (bottom) of a room, \ours writes an initial scene program from the estimated depth and cameras, then refines first its geometry and then its lights and materials; we show the refined geometry and the final render.
Right: on 50 HARMONY300 scenes, \ours has the lowest photometric loss (PL, $\downarrow$) at the lowest cost per scene.
``Astra + Pi3X, SAM~3'' gives Astra the depth and cameras of Pi3X~\cite{pi3} and the object masks of SAM~3~\cite{sam3}, but not our feedback and refinement tools; ``Astra, photo only'' gives it the input photo alone.
HARMONY~\cite{harmony} reports no cost (dashed line).}
\label{fig:teaser}

\end{center}
\vspace{0.6em}
}]
\begin{abstract}
Frontier coding agents such as GPT-6 Astra can now write a whole room as a Blender program, which makes them a promising route to real-to-sim (Real2Sim) reconstruction from a photo or a video. These agents work in a feedback--refinement loop: they render the scene, compare it with the input and edit the scene program. We systematically study this loop and find a problem in each of its two parts. In feedback, the agent struggles to locate errors: it does not know which objects and frames to inspect, and can overlook small misalignments. In refinement, it predicts numerical values, such as object poses and light powers, by trial and error, which is slow and imprecise. Both, however, are well-studied problems in 3D vision. We present \ours, a harness that brings 3D vision into the agentic loop as tools and leaves the judgments to the agent. For feedback, we leverage 3D-based priority queues and frame proposals to tell the agent what to inspect and from which frames, and X-Ray overlays the depth difference and the object's edges on the input, so that even a few-pixel offset becomes visible. For refinement, numerical solvers fit object poses and light powers, and the agent accepts or rejects each fit. \ours lowers the Chamfer Distance of the best prior method on HARMONY300 by 20\% and its photometric loss by half, outperforms all the baselines on two video benchmarks, and builds complete rooms from in-the-wild RGB videos. The project page is at \url{https://kevinxu02.github.io/real2sim-indoor-site/aha3d/}.
\end{abstract}

\section{Introduction}
\label{sec:intro}

Real-to-sim (Real2Sim) reconstruction turns a photo or a video of a scene into a digital twin that is faithful to the input in its geometry, materials and lighting, and that can be edited, rendered and simulated~\cite{digitalcousins,litereality}.
Frontier coding agents, such as GPT-6 Astra, can now write such a scene as a Blender program within minutes~\cite{seig,codeasroom,viga,literealityagent,grase,lego}.
The agent runs inside a \emph{harness}, the code that provides tools and workflows, in a \emph{feedback--refinement} loop: it writes an initial scene program, and in each round it renders the scene, compares the render with the input (feedback) and edits the scene program to reduce the differences (refinement).

\begin{figure*}[t]
  \centering
  \includegraphics[width=\linewidth]{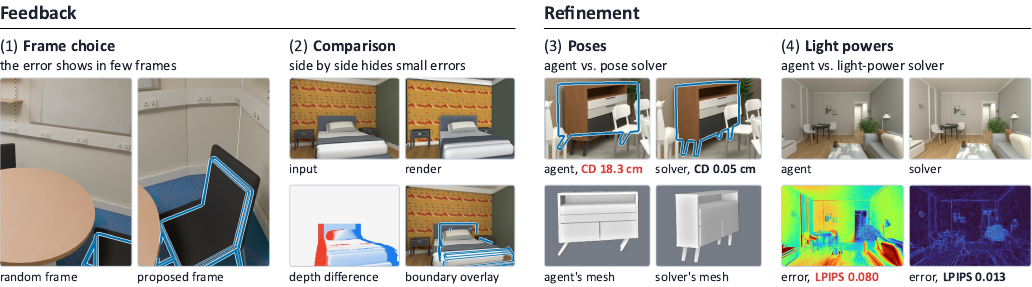}
  \vspace{-8mm}
  \caption{\textbf{Problems of the naive feedback--refinement loop.}
  \emph{Feedback:} (1) a misplaced chair is hard to see on a random frame but clear on a proposed one; (2) a shifted bed looks almost the same as the input side by side, while both parts of X-Ray, the depth difference and the boundary overlay, show the offset clearly.
  \emph{Refinement:} (3) the agent's trial and error leaves a sideboard off, while the pose solver aligns it; (4) the agent leaves a dim light too dark (LPIPS 0.080), while the light-power solver matches the input (0.013).
}
  \label{fig:analysis}
\end{figure*}

However, the scenes that these agents build still have visible errors, such as missing, shifted or wrongly sized objects and lighting or textures unfaithful to the input (\cref{fig:analysis}).
Systematically studying this process with GPT-6 Astra (\cref{sec:analysis}), we find problems in every \emph{feedback--refinement} step.\looseness=-1

\textbf{Feedback: the agent struggles to locate errors.}
The agent sometimes fails to locate which objects and frames to inspect. Even with a frame that clearly shows visible errors, it can easily ignore errors when the render and the input are shown side by side~\cite{subtlebench} (\cref{fig:analysis}, (1) and (2)).

\textbf{Refinement: the agent refines by trial and error.}
It tunes numbers such as the pose of an object or the power of a light by iteratively editing, re-rendering, and comparing. This process is tedious, and at every step, the updates from the agent are far from the best value (\cref{fig:analysis}, (3) and (4)).

Both problems originate from asking the agent to work on what it is not good at: finding small errors by comparing two images and predicting numerical numbers by trial and error.
Both, however, are well-studied problems in 3D vision: geometric comparison can locate the errors and make them visible, and optimization solvers can optimize poses and light powers quickly and accurately.
We present \ours, a harness that brings these 3D vision techniques into the agentic real2sim pipeline as tools and leaves the agent only perform the judgments, such as determine what is wrong with an object and how to fix it (\cref{fig:pipeline}).
Specifically, for \emph{feedback}, we leverage priority queues to rank the objects by their physical errors and find the unexplained regions by their depth error. We design tools to pick the frames that show each item best, and we propose X-Ray to make the errors in the 3D scene visible by projecting the depth difference and the object's edges over the input image.
For \emph{refinement}, we leverage numerical solvers to fit each object's pose and each light's power, and the agent only accepts or rejects the fit.\looseness=-1

Compared with previous work, \ours is both more accurate (\cref{tab:harmony,tab:bvb}) and more cost-efficient (\cref{tab:ablation}).
It outperforms prior systems on reconstructing simulated environment from a single photo or videos (\cref{sec:rq3,sec:ablfeedback,sec:ablrefine}).
\ours is able to reconstruct complete 3D rooms from in-the-wild RGB videos, which have no depth and often have occlusions for each objects.

In summary, we make three contributions:
\begin{itemize}
  \item \textbf{Analysis.} We study the feedback--refinement loop of agentic Real2Sim and find that the agent fails in both parts (\cref{sec:analysis,tab:positioning}).
  \item \textbf{Method.} We present \ours, which brings 3D vision into this agentic loop as tools, including 3D-based priority queues, frame proposals, and X-Ray for feedback, and 3D-based solvers for object poses and light powers for refinement (\cref{sec:method}).
  \item \textbf{Results.} With X-Ray, the agent locates 94\% of the errors instead of 84\%, and with the pose solver it removes 76\% of the pose error at a third of the token cost (\cref{sec:ablfeedback,sec:ablrefine}). As a whole, \ours lowers the Chamfer distance of the best prior method on HARMONY300 by 20\% and its photometric loss by half, and outperforms the baseline on 17 of 19 BVB videos (\cref{tab:harmony,tab:bvb}).
\end{itemize}

\section{Related Work}
\label{sec:related}

\begin{table}[t]
\centering
\caption{\textbf{Comparison with prior work.} Frame ranking: an algorithm that ranks the frames by how well they show an error; Error check: a designed comparison of the generated scene with the input photo or video to show errors; Pose and Lights set by solver: a fixed optimization script sets the values.}
\label{tab:positioning}
\vspace{-0.6em}
\scriptsize
\setlength{\tabcolsep}{3.2pt}
\renewcommand{\arraystretch}{1.1}
\newcommand{\yes}{\ding{51}}
\newcommand{\no}{\textcolor{black!35}{\ding{55}}}
\newcommand{\hd}[1]{\begin{tabular}[b]{@{}c@{}}#1\end{tabular}}
\begin{tabular}{@{}lcccc@{}}
\toprule
 & \multicolumn{2}{c}{Feedback} & \multicolumn{2}{c}{Refinement} \\
\cmidrule(lr){2-3}\cmidrule(l){4-5}
Method & \hd{Frame\\ranking?} & \hd{Error\\check?} & \hd{Pose set\\by solver?} & \hd{Lights set\\by solver?} \\
\midrule
VIGA~\cite{viga} & \no & \no & \no & \no \\
LiteReality-Agent~\cite{literealityagent} & \no & \yes & \yes & \no \\
GRASE~\cite{grase} & \no & \yes & \yes & \no \\
LEGO-Anything~\cite{lego} & \no & \yes & \no & \no \\
\midrule
\textbf{\ours} & \yes & \yes & \yes & \yes \\
\bottomrule
\end{tabular}
\vspace{-1.0em}
\end{table}

\paragraph{Real2Sim reconstruction of rooms.}
Earlier pipelines align CAD models to scans~\cite{scan2cad}, assemble scenes from similar assets~\cite{digitalcousins} or turn RGB-D scans into graphics-ready rooms~\cite{litereality}.
Recent methods reconstruct objects from one image~\cite{sam3d}, chain foundation models from video~\cite{replicateanyscene} or map sparse views to scene programs~\cite{scenix}.
These systems run in a single pass, so an early error can propagate~\cite{grase,lucida}, whereas \ours checks and refines its generated scene against the input photo or video.

\paragraph{Coding agents for 3D scenes.}
VIGA~\cite{viga} runs a feedback--refinement loop with read-only observation tools, structural queries and a memory of past edits.
Its agent picks views, sets values by reasoning over renders and earlier attempts, and ends within a round cap.
VIGA is task-agnostic by design; we trade that generality for Real2Sim-specific evidence and solvers.
Thinking in Blender (SEIG)~\cite{seig} recovers Blender programs from a single image in a similar loop, and Code-as-Room~\cite{codeasroom}, SceneConductor~\cite{sceneconductor} and HARMONY~\cite{harmony} build room-scale scenes from one image.
LEGO-Anything~\cite{lego} adds a plugin that checks requirements the agent declares for named objects and reports their residuals.
The plugin raises the benchmark score of weaker models by more than half but that of Astra by only 2.1\%, which its authors attribute to Astra already avoiding the failures it targets.

\paragraph{Agentic Real2Sim.}
Agentic Real2Sim systems ground the feedback--refinement loop in a real photo or video.
LiteReality-Agent~\cite{literealityagent} edits a room program against RGB-D scans.
Lucida~\cite{lucida} places generated objects with a learned VLM policy, without building walls, floor, ceiling or lights.
Agentic RSR~\cite{agenticrsr} and Agentic Real2Sim~\cite{agenticreal2sim} simulate robot workspaces and interactions from video.
Concurrent work GRASE~\cite{grase} also fits object poses with ICP, but its agent picks the frames to check itself.
Some of these systems check each object when placing it~\cite{grase,lucida}, but none re-reviews every object after later edits, and in all of them the agent (in Lucida, a learned policy) decides what evidence to look at.
\cref{tab:positioning} compares these harnesses on the two design choices: feedback and refinement.

\paragraph{Tool use and verification for LLM agents.}
Tool-using language models decide themselves which tool to call and when~\cite{toolformer,react}.
Self-correction without outside feedback tends to lower accuracy~\cite{huang2024selfcorrect}.
Tyen \etal~\cite{tyen2024} trace this to finding rather than fixing: models locate few of their own reasoning mistakes but correct many once told where they are.
Agents also terminate prematurely~\cite{terminalbench2}.
The harness around the model matters as well: SWE-agent~\cite{sweagent} shows that the agent's interface, which sets its actions and the feedback it receives, improves an agent without changing the model.
Harnesses for the same model differ by up to 6$\times$ in benchmark performance~\cite{metaharness}.
We bring the idea of Tyen \etal~\cite{tyen2024} to Real2Sim: priority queues, frame proposals and X-Ray separate finding an error from fixing it.

\paragraph{Lighting and appearance recovery.}
Indoor inverse rendering recovers lighting and materials from a single image~\cite{li2020inverse} or from multi-view images of a known mesh~\cite{fipt,iris}.
Real2Sim agents place lights without fitting their powers~\cite{literealityagent,grase} or build no lights~\cite{lucida}.
We fit only the power of each light and leave the layout of the lights to the appearance agent.\looseness=-1

\section{Analysis of Agentic Real2Sim}
\label{sec:analysis}
We run GPT-6 Astra in a naive feedback--refinement loop on 50 scenes from HARMONY300~\cite{harmony} and LiteReality~\cite{litereality}.
As in prior work~\cite{literealityagent,viga,lego}, the agent itself picks the frames to inspect, compares them with the render, edits the scene program and decides when to stop.
We find failures in both parts of the loop (\cref{fig:analysis}), and propose the controlled experiments to quantify the failure cases (\cref{sec:ablfeedback,sec:ablrefine}).

\paragraph{Feedback: the agent struggles to locate errors.}
In the feedback step, the agent picks frames from a long video, renders them, and compares each render with the input.
This fails in two ways.
First, the agent does not know where to look.
It checks the frames one by one, and each check adds images to its context; yet many of the frames it picks show the object small or occluded, so the error cannot be seen there at all.
It also cannot tell what it has missed, so it stops once the chosen frames look right (\cref{fig:analysis}, (1)).
The choice of frames matters: repairing a moved object from two random frames leaves a CD of 1.51\,cm, nearly twice the 0.87\,cm from well-chosen frames (\cref{tab:views}).
Second, even on a good frame, it cannot see small errors.
A slightly misplaced object changes only a few pixels, which are hard to locate when we present the images side-by-side (\cref{fig:analysis}, (2)).

Neither problem, however, can be easily located with 3D.
To find where to look, simple 3D checks can flag suspicious objects: collisions and floating objects suggest misplacement, and large depth errors that no object covers suggest missing objects.
To make errors visible, we show the depth difference between the render and the input and draw the object's edges over the input image, which makes even a small offset visible (\cref{fig:analysis}, (2)).

\begin{figure*}[t]
  \centering
  \includegraphics[width=\linewidth]{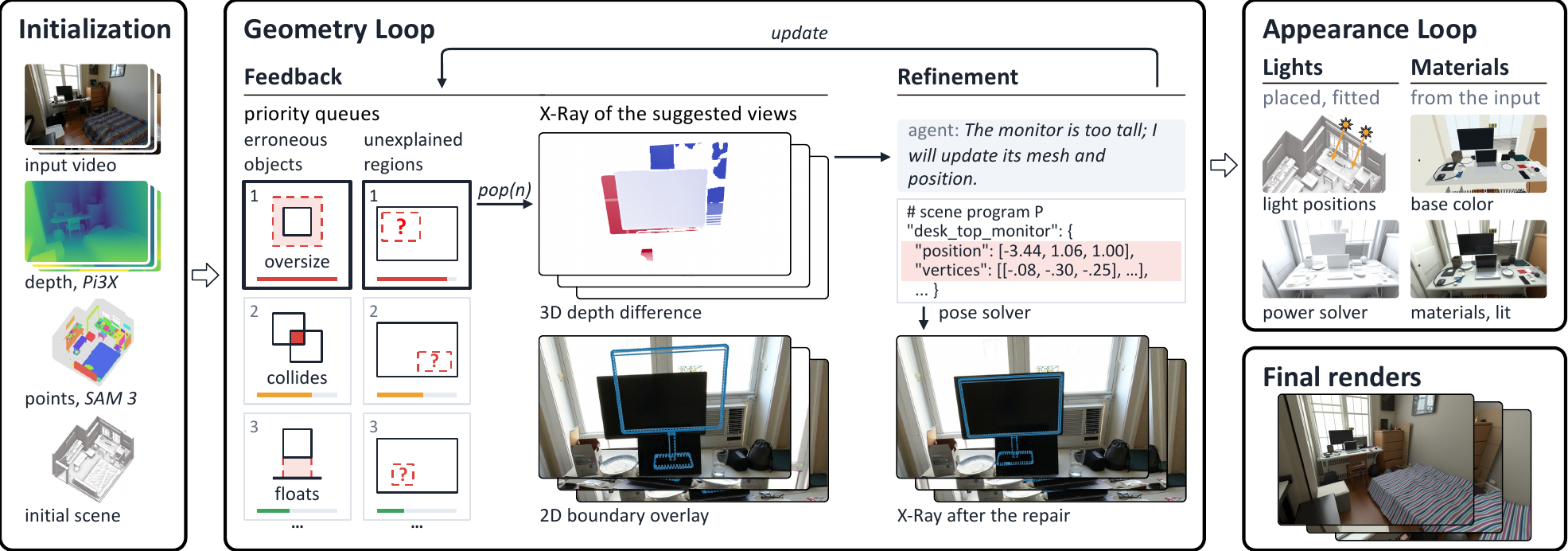}
  \vspace{-5mm}
  \caption{\emph{Overview of \ours.}
  (1)~Initialization: Pi3X and SAM~3 measure the reference depth and the reference points of each object, and the geometry agent writes the scene program $P$.
  (2)~Geometry refinement: in each round, two priority queues rank the objects by their physical errors and the unexplained regions by their depth error; the geometry agent takes an item from the queues (here a monitor built too tall) and inspects it on its proposed frames with X-Ray, then repairs it by editing $P$ or running the pose solver; the scene is rebuilt and the queues are ranked again.
  (3)~Appearance refinement: the appearance agent places the lights (here outside the two windows) and the light-power solver fits their powers; the agent chooses the materials, whose base color is taken from the input frames. }
  \label{fig:pipeline}
\end{figure*}

\paragraph{Refinement: the agent refines slowly by trial and error.}
In prior work~\cite{viga,literealityagent,lego}, the agent refines the scene by trial and error: it edits the scene, re-renders it and compares the render with the input, over and over.
Yet, many edits only need an exact numerical number, such as an object's position and rotation or a light's power.
The agent cannot read these numbers from images, so it guesses, re-renders and looks again, often overshooting or stopping once the result looks roughly right.
Each trial costs a render and a model call, and the result still stays far from the best value (\cref{fig:analysis}, (3) and (4); \cref{tab:ablation}).
After four rounds, the agent removes only 32\% of the pose error of moved objects, at a cost of \$0.54 per image, while a direct fit of each pose to the object's reference points removes 73\% with no model call.
Likewise, it leaves the light powers off by a factor of about 1.4, while a direct fit of the powers is off by only 1.02.
Finding each such number is a low-dimensional problem with a clear objective, which a simple optimizer solves faster and more accurately than the agent.

\paragraph{Takeaway.} These failures share one pattern: the agent works in one complex system that entangles everything together, including locating frames, determining errors, fitting numbers, and improving the scene program. Many of the steps in this system can be easily fixed with the 3D.
Our intuition is to split the work: deterministic code locates and displays the errors and fits the numbers, and the agent keeps the semantic judgments, such as what is wrong with an object and how to fix it.
\cref{sec:method} applies this intuition.

\section{Our Method}
\label{sec:method}

\ours is built on the intuition from \cref{sec:analysis}.
We first describe an overview of our pipeline (\cref{sec:overview}), and then discuss the detailed deterministic code that locates errors and presents errors to the agent (\cref{sec:check}). The numerical solvers then fit object poses and light powers, and the agent then accepts or rejects (\cref{sec:repair}).

\subsection{Overall Pipeline}
\label{sec:overview}

\ours turns a single photo or an in-the-wild video of a environment, with frames $\{I_c\}_{c \in \mathcal{C}}$, into a \emph{scene program} $P$, a Python script that builds the room in Blender~\cite{blender}.
Two agents write $P$: a \emph{geometry agent} for the geometry and an \emph{appearance agent} for the lights and materials.
Our pipeline has three stages (\cref{fig:pipeline}): initialization builds an initial rough scene, geometry refinement corrects the geometry, and appearance refinement adds the lights and materials.

\paragraph{1. Initialization.}
\label{sec:observe}

Since RGB frames alone do not reveal the metric 3D geometry of an environment, we first estimate it with 3D vision models. Specifically, we leverage
Pi3X~\cite{pi3} to predict the camera pose and the metric depth of each frame, which we call the \emph{reference depth} $D_c$ of frame $c$, and SAM~3~\cite{sam3} to segment each object, which masks the reference depth and lifts it to a set of 3D points (\emph{reference points}).

From these inputs, the geometry agent first writes an \emph{object log} that records the name, rough shape, size, and location of every object; this log becomes the object queue of the refinement loop (\cref{sec:check}).
The agent then initializes the scene program $P$: it builds the room shell by stating which walls exist and how they connect and fitting planes to the reference depth to place the walls, floor and ceiling. We then build the geometry of each object as a separate mesh, whose size, shape, and pose come from its reference points.
This initial scene is rough, and the following refinement loop improves it.

\paragraph{2. Geometry refinement.}
\label{sec:control}
After initialization, the geometry is refined over several rounds, each with three steps:
\begin{enumerate}
    \item \textbf{Priority queues.} We render the scene, compare it with the input frames, and rank the objects and the unexplained regions by the severity of their errors (\cref{sec:check}).
    \item \textbf{Inspection.} The geometry agent picks items from the priority queues and inspects each on its proposed frames with X-Ray (\cref{sec:check}).
    \item \textbf{Repair.} For each problematic item, the agent edits $P$ to fix the mesh or add a missing object, or runs the pose solver to fit its pose (\cref{sec:repair}).
\end{enumerate}
The scene is then rebuilt for the next round, and the loop ends when the agent asks for no further repair or after a fixed number of rounds.
All steps run with a deterministic workflow, such as rendering, ranking the queues, and preparing the X-Ray images. We compare this deterministic workflow with an agent that runs the loop in \cref{sec:supp_agent}.

\paragraph{3. Appearance refinement.}
\label{sec:appearance}
For lights, the appearance agent chooses their positions, and the light-power solver fits their powers (\cref{sec:repair}).
For materials, the color of each surface is taken from the input frames.
For walls and floors, we copy the visible part of each plane from the input, fill the hidden part by tiling a patch that the agent picks, and remove the baked-in shading.
For each object, the agent picks a color source: the input frame projected onto it, a clean input patch tiled over it, a plain color, or a predefined material.
The agent also names a material type for each object, such as wood or metal, which sets the remaining parameters such as roughness.\looseness=-1

\subsection{Feedback: 3D-Based Reference Check}
\label{sec:check}
As shown in \cref{sec:analysis}, the agent can miss errors for two reasons: it does not know where to look, and it cannot observe what is wrong.
We address the first with priority queues and frame proposals, and the second with X-Ray.

\paragraph{Priority queues.}
In each round, before the agent acts, we rank two priority queues:
\begin{itemize}
    \item \textbf{Objects.} This queue holds every object of the object log (\cref{sec:observe}). We check the bounding boxes of each object to determine collisions or contacts, and flag objects with physical errors, such as two objects that interpenetrate or one that floats above its support. The objects are ranked by the severity of these errors.
    \item \textbf{Unexplained regions.} Regions of large depth error that no object covers often indicate a missing object, so we rank them by how much valid depth they cover, their size and their median relative depth error.
\end{itemize}

\paragraph{Frame proposals.}
For each object that the agent picks, we propose the frames that the agent can best inspect it. Specifically, we first take the frame in which the object covers the most pixels, and then greedily add frames that also show the object well but whose cameras are far from those already chosen, so that each new frame shows the item from a different viewing angle.

\paragraph{X-Ray.}
Instead of showing two images side-by-side, X-Ray projects the 3D object into the 2D image and shows how an object differs from the input on each proposed frame. We overlay the two images in two ways:
\begin{itemize}
    \item \textbf{3D depth difference.} The difference between the rendered depth of the mesh and the reference depth $D_c$ reveals errors in distance and scale along the viewing ray.
    \item \textbf{2D boundary overlay.} Since the reference depth can be noisy, X-Ray also projects the edges of the mesh onto the frame, where an error in position, rotation or scale shows as an offset between the edges and the object in the image, even when it is only a few pixels.
\end{itemize}

\subsection{Refinement: Solvers for Pose and Lighting}
\label{sec:repair}
Once the feedback shows what is wrong, the agents repair the scene: the geometry agent fixes meshes and adds missing objects, and the appearance agent places the lights and sets the materials.
Two repairs, the pose of an object and the power of a light, need exact numbers that the agent works poorly by trial and error (\cref{sec:analysis}). We fit them with solvers, while the agent can choose to accept or reject the fit.\looseness=-1

\paragraph{Pose solver.}
When an object is misplaced, the geometry agent calls the pose solver instead of editing the pose by hand.
The solver looks for the rigid motion that moves the mesh onto its reference points.
ICP~\cite{chen1992,besl1992} is the standard tool for this: it matches each point to the nearest point of the mesh, moves the mesh to shorten the matches, and repeats.
Yet, plain ICP is unreliable here: the points are noisy, and a free fit can tilt a chair or lift it off the floor.
To prevent this, our geometry agent states what the object rests on, such as the floor or a desk top, and the solver only slides and turns the object on that surface.
A fit to noisy points can still be wrong, so the geometry agent sees the object's X-Ray image before and after the fit and keeps the fit only if it looks right.

\paragraph{Light-power solver.}
Once the appearance agent has placed the lights, the solver fits their powers so that the render matches the input frames.
The light powers are coupled: raising one light brightens the whole room, so tuning them one at a time by trial and error rarely converges.
We instead fit all powers at once, using the \emph{linearity of light transport}~\cite{debevec2000}: the image of a room lit by several lights is the sum of its images under each light alone, and scaling the power of a light scales its image by the same factor.
For each light $\ell$ and each of a few keyframes $c$, we render the frame with only light $\ell$ turned on, which gives an image $B_{\ell c}$.
The render of frame $c$ under any light powers is then a weighted sum of these images:
\begin{equation}
  \hat{I}_c(\theta) = F_c + \textstyle\sum_{\ell} e^{\theta_\ell} B_{\ell c},
  \label{eq:render}
\end{equation}
where $e^{\theta_\ell}$ scales the current power of light $\ell$ ($\theta_\ell = 0$ keeps it unchanged), and $F_c$ is the render of frame $c$ with all fitted lights turned off.
We fit $\theta$ by minimizing a robust photometric loss between $\hat{I}_c(\theta)$ and the input frames, with a small regularizer on $\theta$ (\cref{sec:supp_appearance}).
This needs no further render or agent call, and is faster and more accurate than trial and error (\cref{sec:ablrefine}).

\section{Experiments}\label{sec:exp}

\subsection{Experimental Setup}\label{sec:setup}

\paragraph{Datasets.}
We evaluate on three benchmarks, one of single photos and two of videos.
\textbf{HARMONY300}~\cite{harmony} (photos) has 300 indoor scenes: 100 synthetic 3D-FRONT renders with 3D ground truth and 200 in-the-wild photos.
\textbf{BVB}~\cite{bvb} (videos) asks a system to rebuild a real indoor video as a Blender program; we use 19 of its 288 test scenes (9 ARKitScenes, 6 ScanNet, 4 ScanNet++).
\textbf{NYC apartment}~\cite{zipnerf,smerf} (videos) has a video of each of five rooms from Zip-NeRF; each room is built from 17 to 56 of its frames and scored at the other frames, 555 in total.

\paragraph{Metrics.}
For geometry on HARMONY300, we report the Chamfer distance (CD) and the F-score at a distance threshold of 0.1 (F@0.1) against the ground truth of the 100 synthetic scenes, both in the normalized coordinates of HARMONY's scorer.
The NYC apartment has no ground-truth geometry, so there we score the geometry against Pi3X~\cite{pi3} depth at each held-out frame, by the absolute relative depth error (AbsRel) and by the F-scores of the 3D points at 0.02 and 0.05 COLMAP units (F@.02, F@.05).
For appearance, we report LPIPS~\cite{lpips} between the render and the photo, together with N-CLIP, one minus the CLIP similarity of the two images, and photometric loss (PL), their pixel mean squared error~\cite{harmony} on the input view of HARMONY300, and on the held-out frames of the NYC apartment, together with PSNR and SSIM.
On BVB, we render the program along the source camera and report BVB's latent similarity (LS): a frozen V-JEPA~2.1~\cite{vjepa21} encoder embeds 64 frames of the source video and of the render, Layout compares the features of corresponding image patches and Motion the features pooled over the whole clip, and LS is their mean.
We do not run BVB's second score, Dual VQA, so we report LS and not its overall score.
For cost, we count the tokens of every model call and report them with their price in dollars, on the NYC apartment and in the ablations.
\cref{sec:ablfeedback} defines the metrics of the ablations.

\paragraph{Agents.}
Unless stated otherwise, the geometry agent runs GPT-6 Astra and the appearance agent GPT-6.1 Sol (\cref{sec:method}).

\begin{table}[t]
\centering\footnotesize
\setlength{\tabcolsep}{3.5pt}
\begin{tabular}{@{}lccccc@{}}
\toprule
& \multicolumn{2}{c}{Geometry} & \multicolumn{3}{c}{Appearance} \\
\cmidrule(lr){2-3}\cmidrule(l){4-6}
Method & CD$\downarrow$ & F@0.1$\uparrow$ & N-CLIP$\downarrow$ & PL$\downarrow$ & LPIPS$\downarrow$ \\
\midrule
SAM~3D~\cite{sam3d}$^*$ & 0.056 & 81.79 & 0.139 & 0.065 & -- \\
Gen3DSR~\cite{gen3dsr} & 0.057 & 78.33 & 0.218 & 0.054 & -- \\
CAST~\cite{cast} & 0.052 & 85.70 & 0.183 & 0.087 & -- \\
3D-ReGen~\cite{regen3d} & 0.060 & 78.87 & 0.146 & 0.089 & -- \\
VIGA~\cite{viga} & 0.055 & 83.90 & 0.184 & 0.074 & -- \\
GPT-6 Astra & 0.061 & 77.44 & 0.132 & 0.057 & -- \\
HARMONY~\cite{harmony} & 0.049 & 89.82 & 0.107 & 0.053 & 0.563 \\
\midrule
\ours & \textbf{0.039} & \textbf{91.89} & \textbf{0.084} & \textbf{0.025} & \textbf{0.395} \\
\bottomrule
\end{tabular}
\caption{\textbf{Comparison on HARMONY300 (single photo).}
Geometry on the 100 synthetic scenes with ground truth; appearance on all 300 scenes at the input view.
Baseline numbers are from HARMONY~\cite{harmony}, which does not report LPIPS; we compute HARMONY's LPIPS from its released scenes (--: not reported).
$^*$Given HARMONY's object masks. Best in \textbf{bold}.}
\label{tab:harmony}
\end{table}

\begin{table}[t]
\centering\footnotesize
\setlength{\tabcolsep}{3.5pt}
\begin{tabular}{@{}lcccccc@{}}
\toprule
& \multicolumn{3}{c}{BVB reference harness} & \multicolumn{3}{c}{\ours} \\
\cmidrule(lr){2-4}\cmidrule(l){5-7}
Subset ($N$) & Layout & Motion & LS & Layout & Motion & LS \\
\midrule
ARKitScenes (9) & 89.25 & 91.72 & 90.49 & \textbf{91.88} & \textbf{93.94} & \textbf{92.91} \\
ScanNet (6)     & 85.63 & 88.44 & 87.03 & \textbf{90.47} & \textbf{92.51} & \textbf{91.49} \\
ScanNet++ (4)   & 88.89 & 91.81 & 90.35 & \textbf{91.26} & \textbf{93.32} & \textbf{92.29} \\
\midrule
All (19)        & 88.03 & 90.71 & 89.37 & \textbf{91.31} & \textbf{93.36} & \textbf{92.33} \\
\bottomrule
\end{tabular}
\caption{\textbf{Comparison on BVB (video).}
LS: latent similarity, the mean of Layout and Motion ($\times$100, higher is better), averaged over the $N$ scenes of each subset.
Best in \textbf{bold}.}
\label{tab:bvb}
\end{table}

\begin{figure*}[t]
\centering\footnotesize
\setlength{\tabcolsep}{1pt}\renewcommand{\arraystretch}{0.9}
\definecolor{nycred}{RGB}{228,36,36}
\definecolor{nycgreen}{RGB}{24,172,72}
\tikzset{
  qbox/.style={line width=0.6pt, line join=miter},
  qframe/.style={qbox, draw=white, dash pattern=on 1.8pt off 1.2pt, preaction={draw=black, draw opacity=0.4, line width=1.0pt, solid}},
  qbase/.style={qbox, draw=nycred},
  qours/.style={qbox, draw=nycgreen},
}
\newcommand{\qimg}[3]{\begin{tikzpicture}
  \node[anchor=south west, inner sep=0] (im) {#1};
  \begin{scope}[x={(im.south east)}, y={(im.north west)}]
    \foreach \xa/\ya/\xb/\yb in {#3} {\draw[#2] (\xa,{1-\ya}) rectangle (\xb,{1-\yb});}
  \end{scope}
\end{tikzpicture}}
\newcommand{\qtrio}[4]{\qimg{#1}{qframe}{#4} & \qimg{#2}{qbase}{#4} & \qimg{#3}{qours}{#4}}
\begin{tabular}{@{}cccccc@{}}
Input photo & HARMONY~\cite{harmony} & \ours & Input photo & HARMONY~\cite{harmony} & \ours \\
\qtrio{\includegraphics[width=0.163\textwidth]{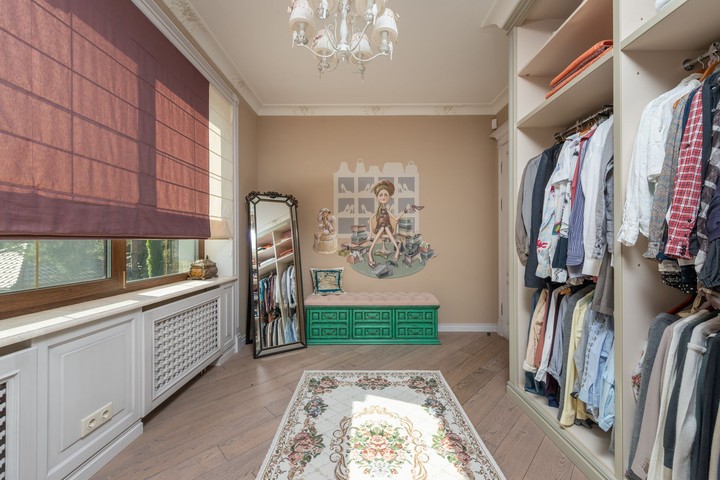}}{\includegraphics[width=0.163\textwidth]{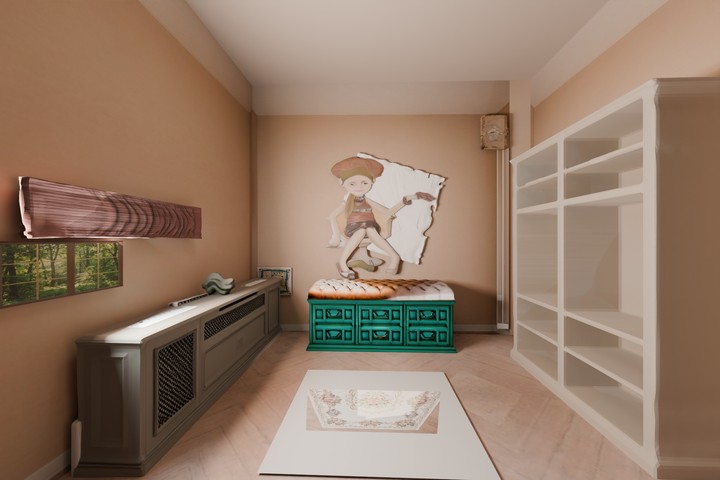}}{\includegraphics[width=0.163\textwidth]{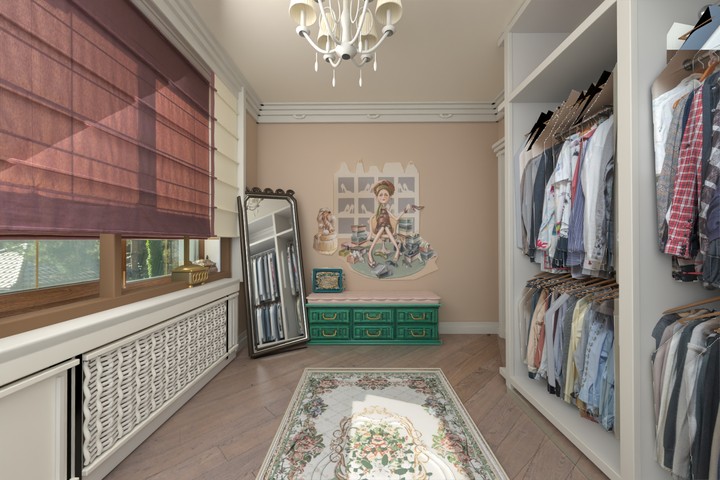}}{0.71/0.18/0.99/0.93, 0.33/0.39/0.44/0.76} &
\qtrio{\includegraphics[width=0.163\textwidth]{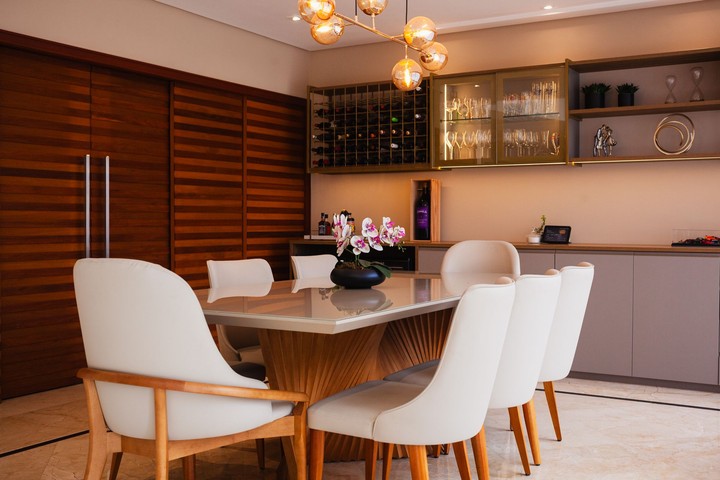}}{\includegraphics[width=0.163\textwidth]{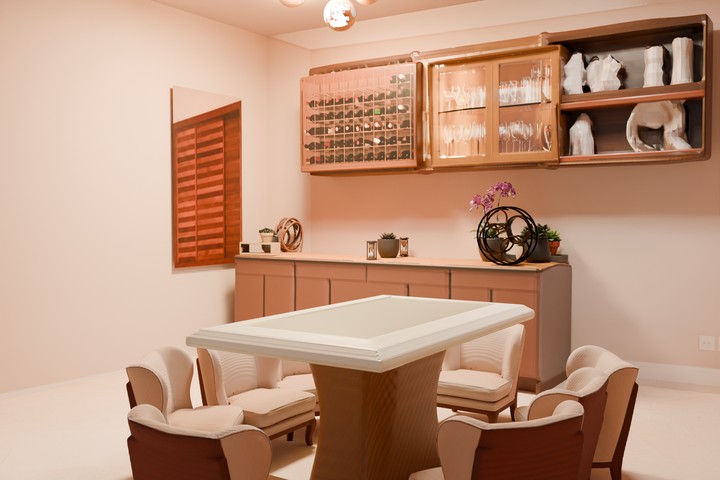}}{\includegraphics[width=0.163\textwidth]{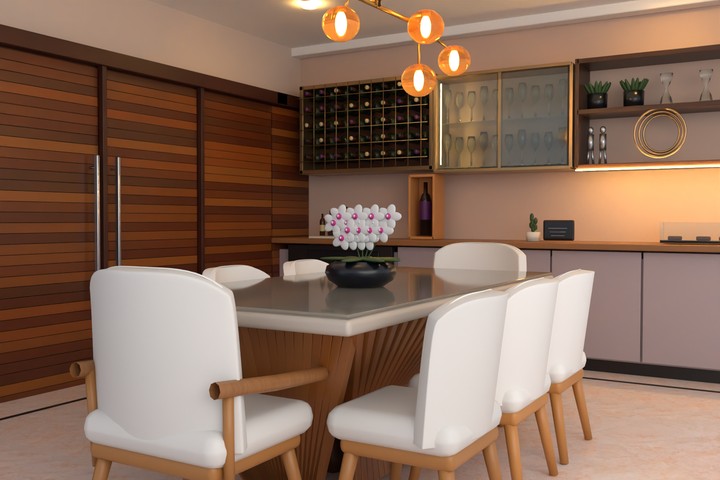}}{0.01/0.06/0.41/0.51, 0.43/0.54/0.83/0.99} \\[2pt]
Held-out frame & GPT-6 Astra & \ours & Held-out frame & GPT-6 Astra & \ours \\
\qtrio{\includegraphics[width=0.163\textwidth]{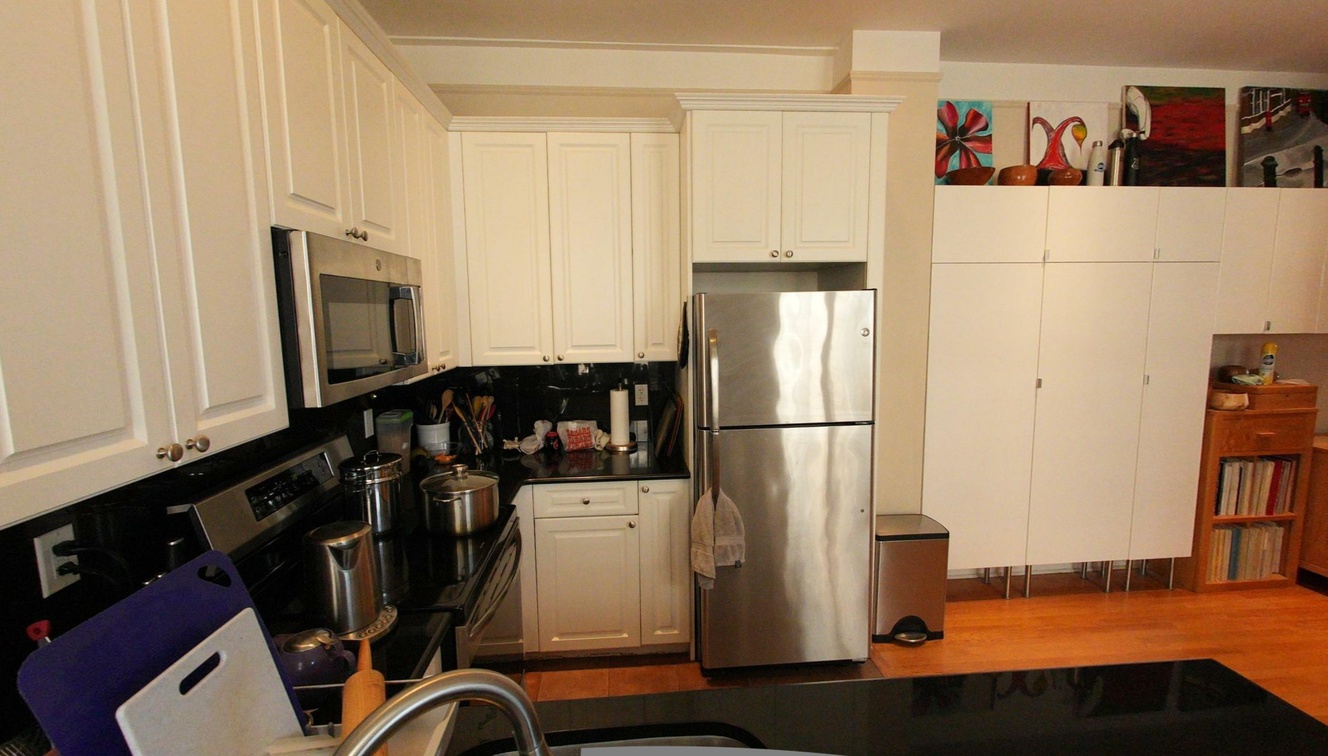}}{\includegraphics[width=0.163\textwidth]{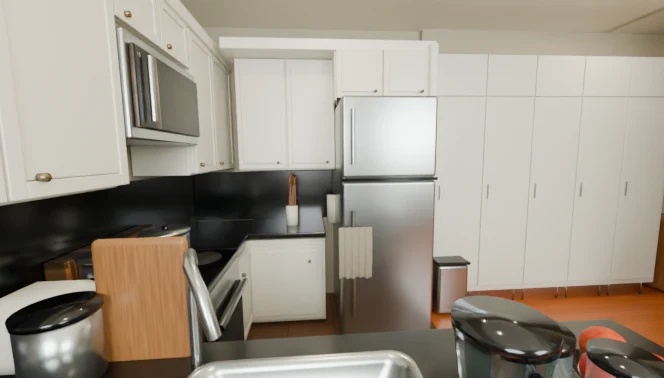}}{\includegraphics[width=0.163\textwidth]{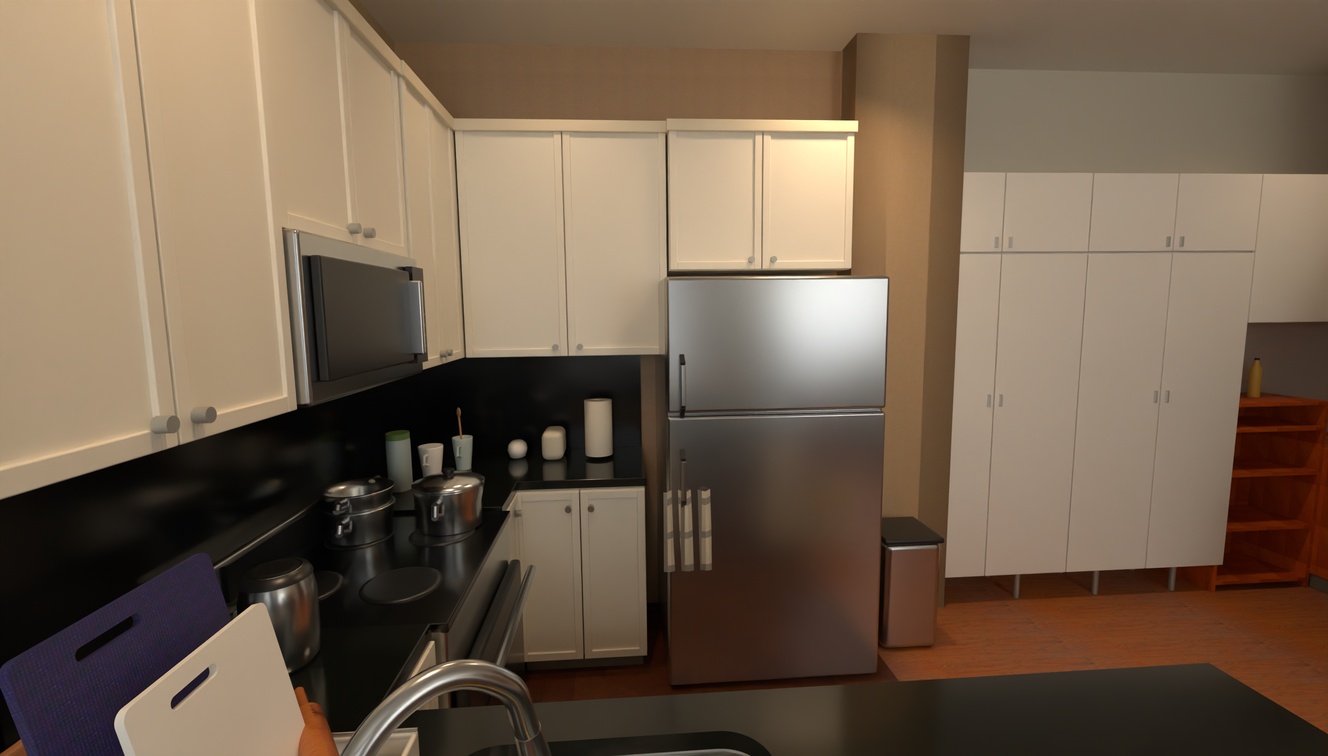}}{0.19/0.28/0.34/0.56, 0.01/0.70/0.30/0.99} &
\qtrio{\includegraphics[width=0.163\textwidth]{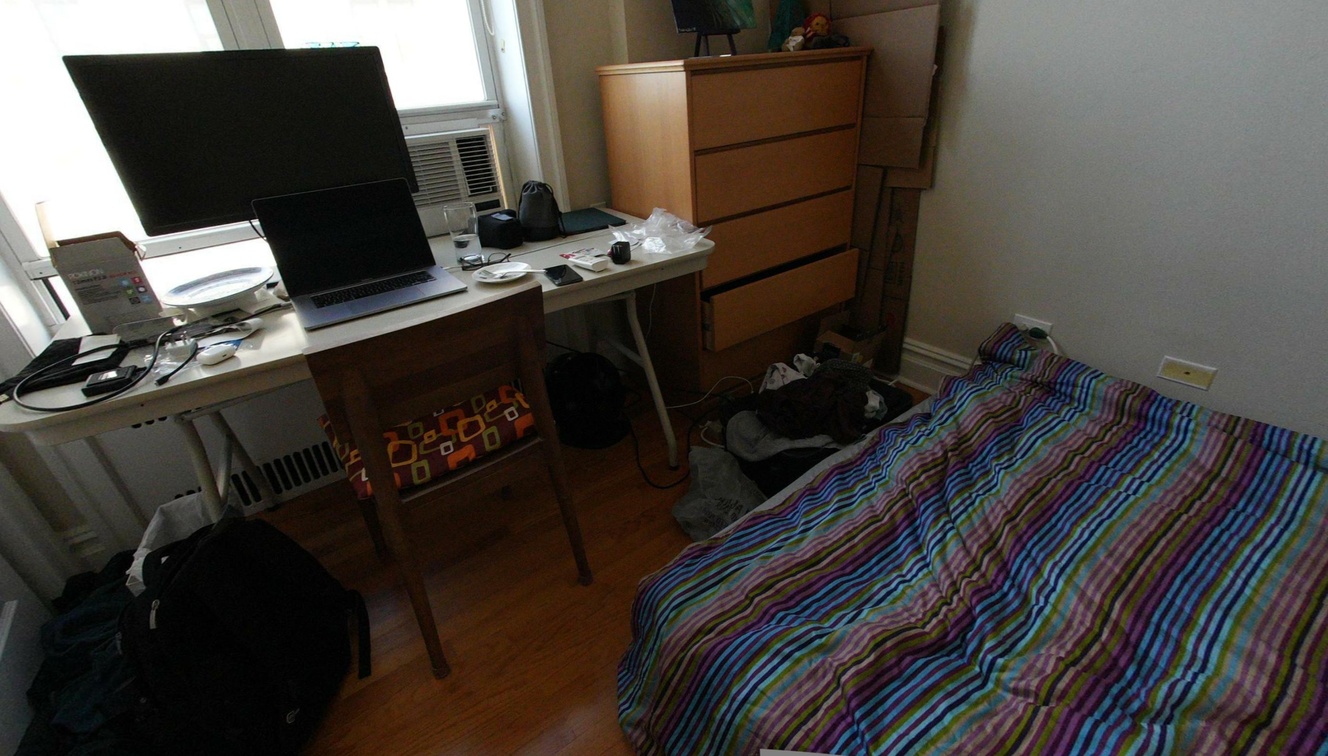}}{\includegraphics[width=0.163\textwidth]{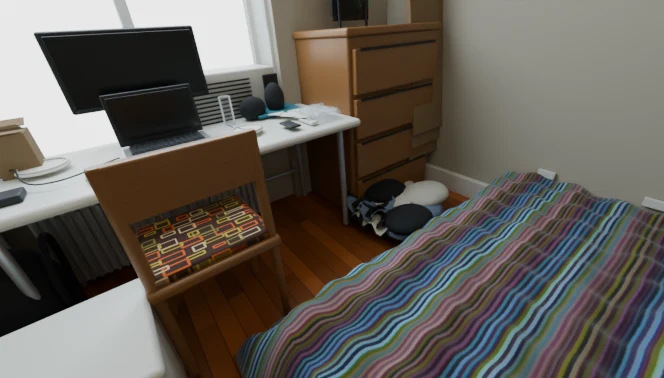}}{\includegraphics[width=0.163\textwidth]{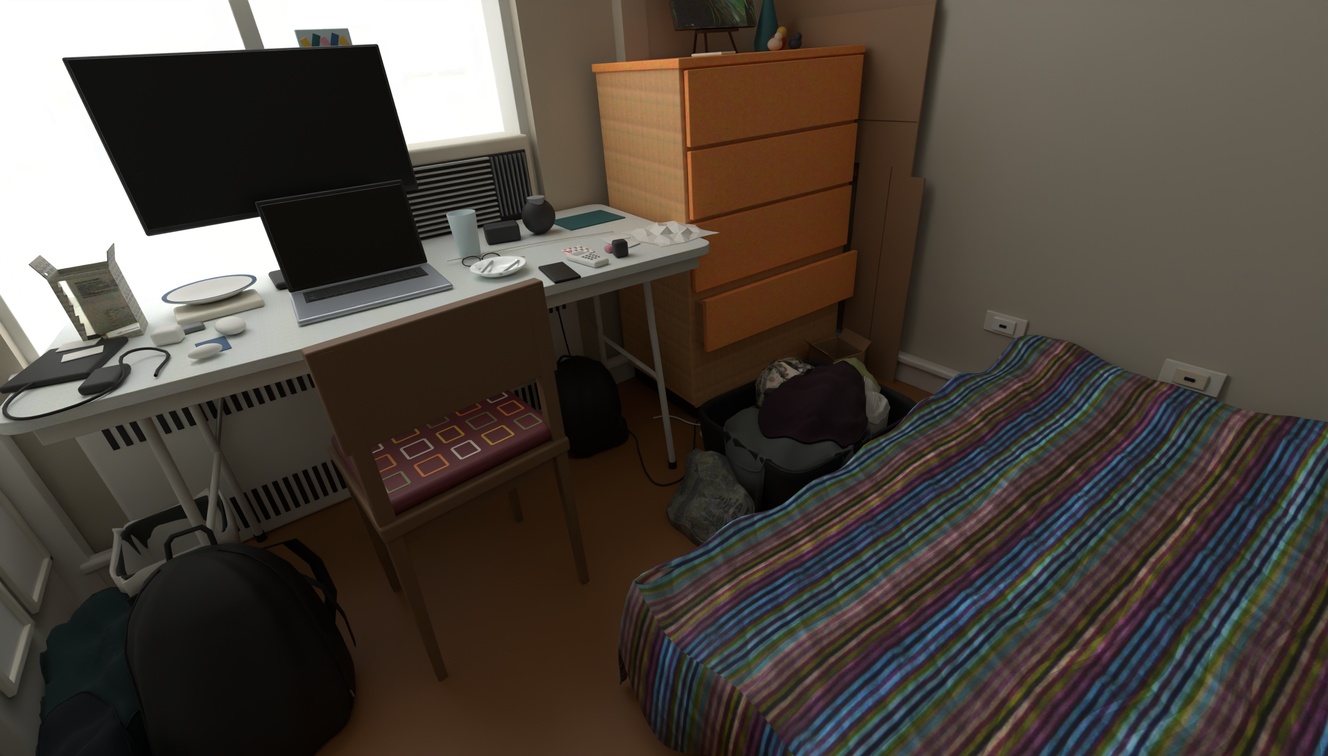}}{0.24/0.47/0.46/0.97, 0.51/0.42/0.74/0.67} \\
\qtrio{\includegraphics[width=0.163\textwidth]{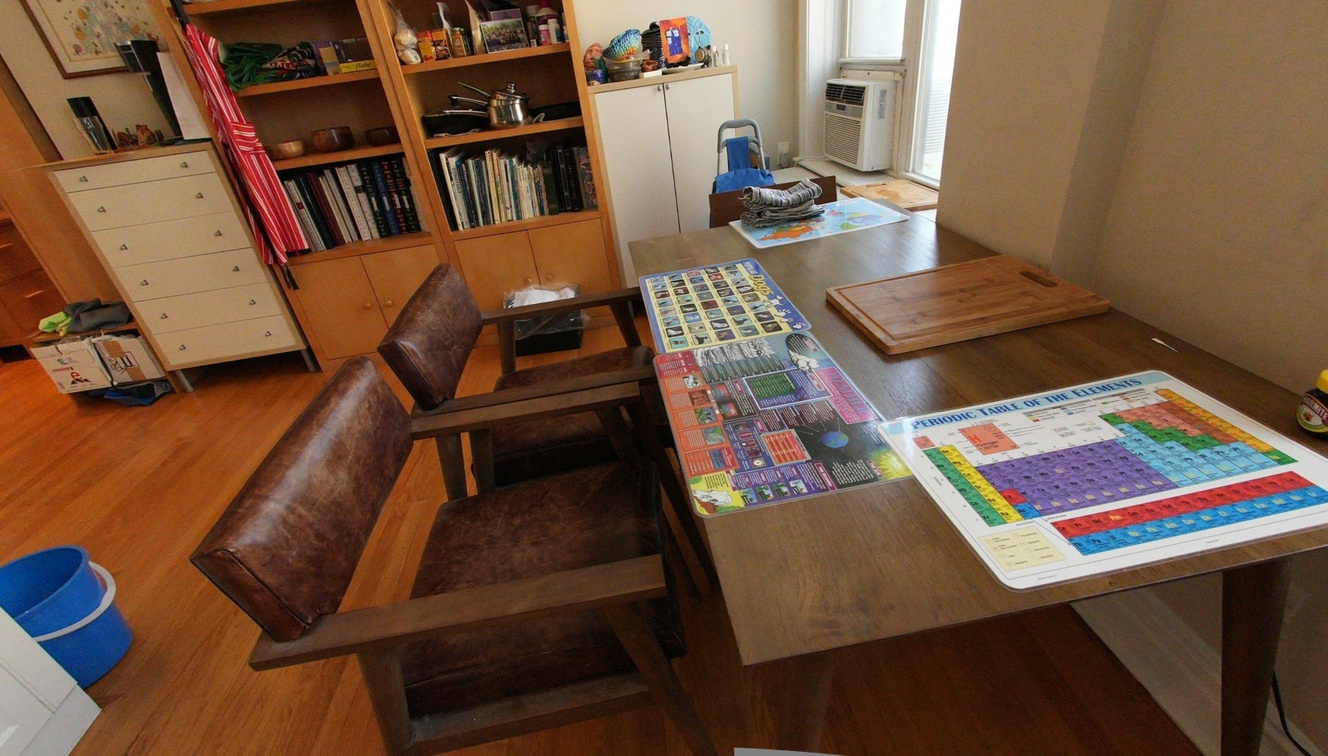}}{\includegraphics[width=0.163\textwidth]{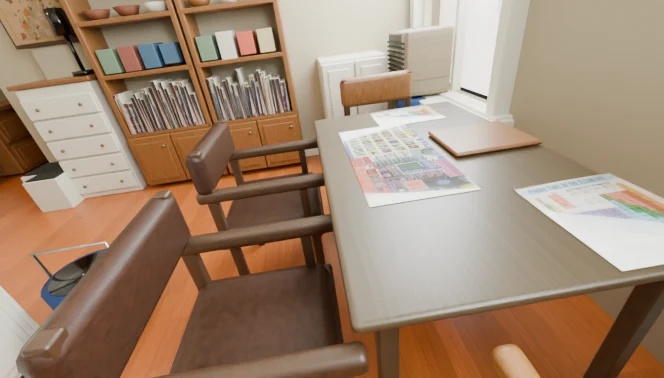}}{\includegraphics[width=0.163\textwidth]{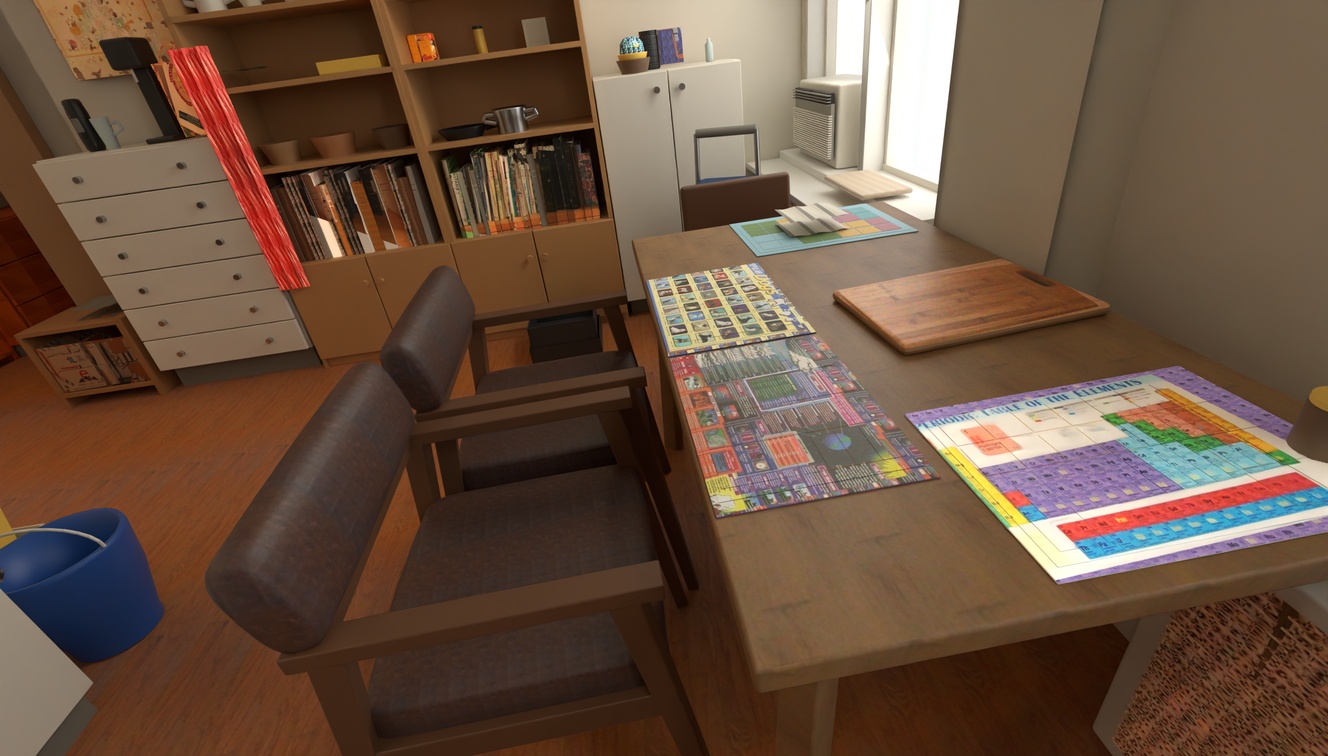}}{0.14/0.36/0.52/0.98, 0.02/0.01/0.34/0.32} &
\qtrio{\includegraphics[width=0.163\textwidth]{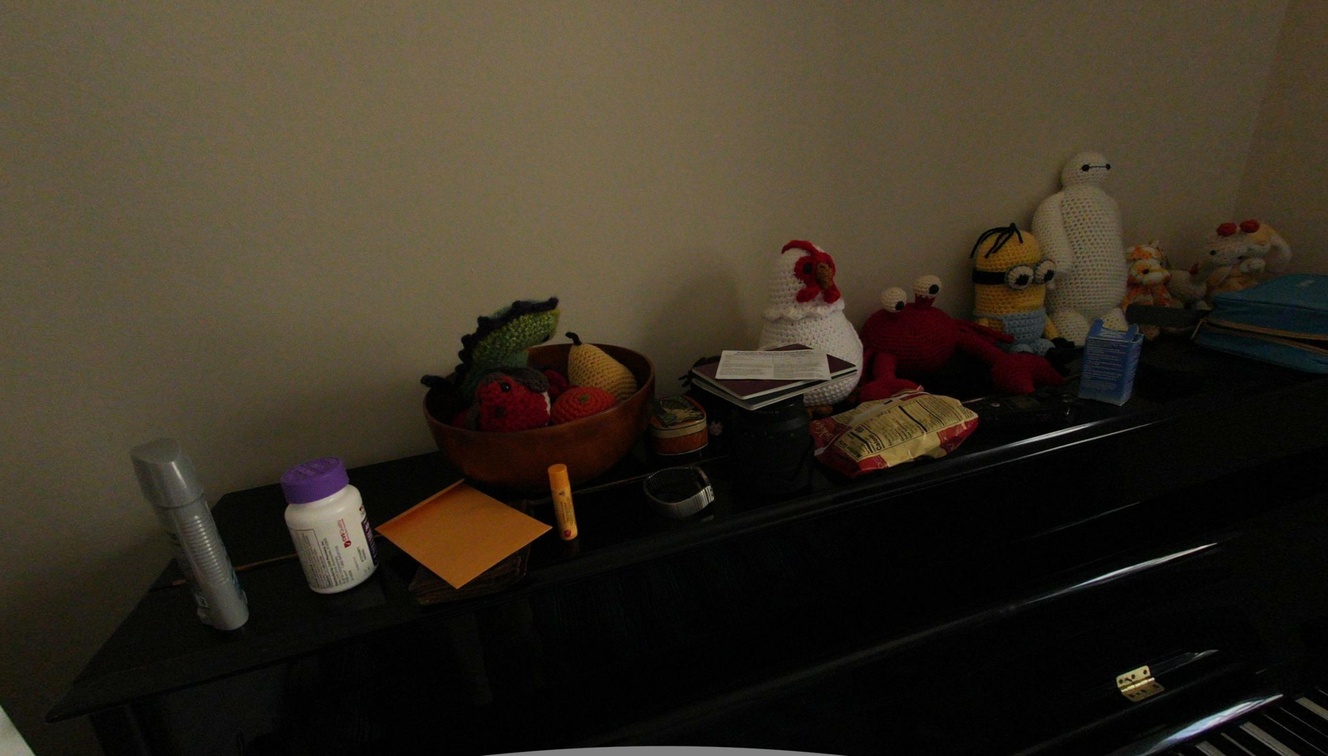}}{\includegraphics[width=0.163\textwidth]{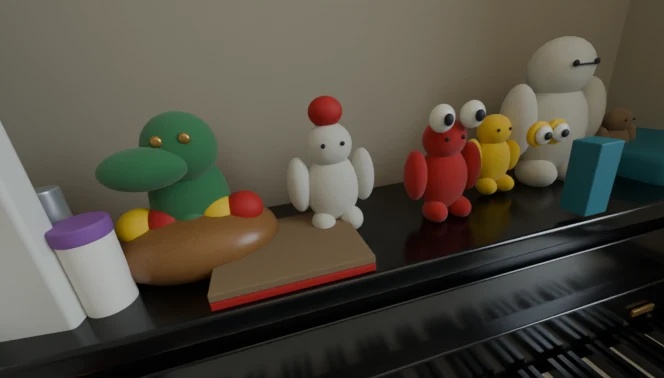}}{\includegraphics[width=0.163\textwidth]{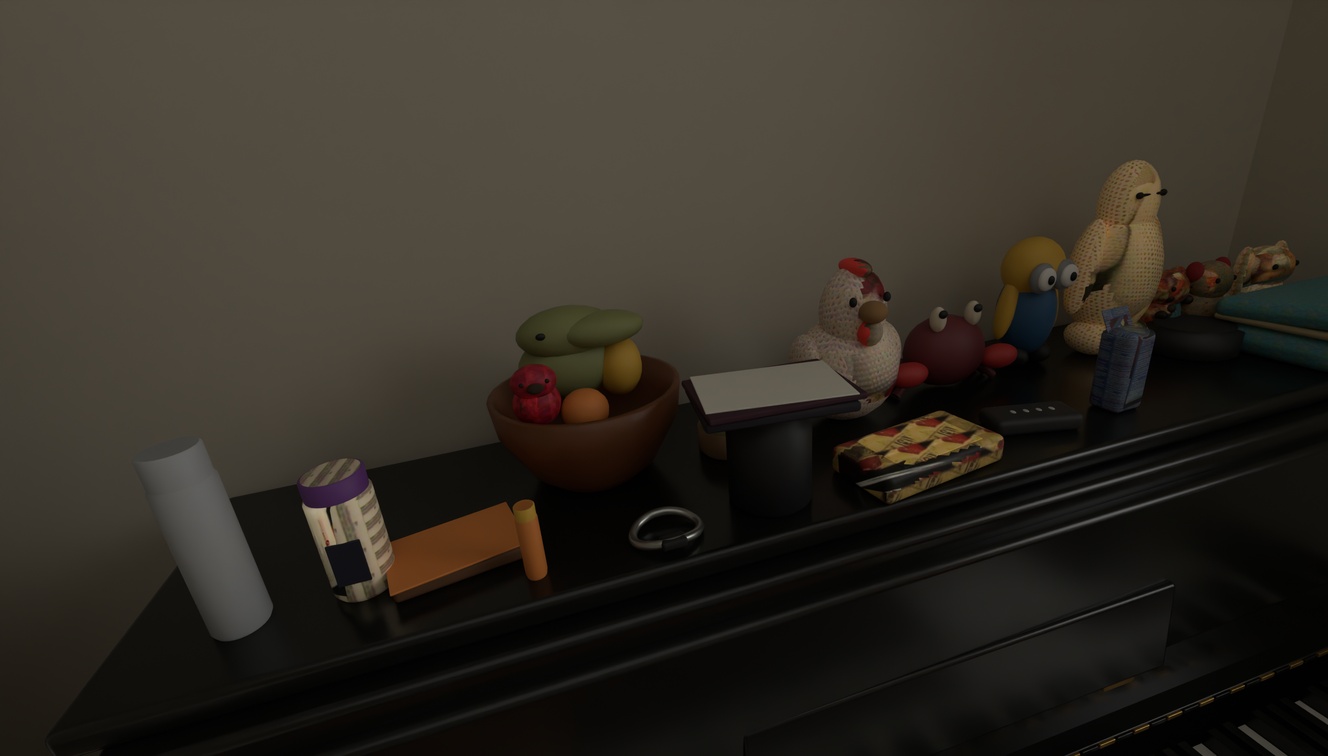}}{0.32/0.38/0.54/0.67, 0.08/0.58/0.29/0.87} \\
\end{tabular}
\vspace{-2.5mm}
\caption{\textbf{Qualitative comparison.}
Top: single photos from HARMONY300, against HARMONY's released renders.
Bottom: two videos of the NYC apartment~\cite{zipnerf,smerf}, against GPT-6 Astra with Pi3X and SAM~3~\cite{pi3,sam3}; each video at two held-out frames, with both scenes rendered at their cameras.
\ours is closer to the input in object shapes, layout, colors and lighting; more in \cref{sec:supp_qual}.
Boxes mark regions where the scenes differ most from the input.}
\label{fig:qual}\label{fig:qual_astra}\vspace{-6pt}
\end{figure*}

\begin{table}[t]
\centering\footnotesize
\setlength{\tabcolsep}{3pt}
\begin{tabular}{@{}lcccccc@{}}
\toprule
& \multicolumn{3}{c}{Geometry} & \multicolumn{3}{c}{Appearance} \\
\cmidrule(lr){2-4}\cmidrule(l){5-7}
Method & AbsRel$\downarrow$ & F@.02$\uparrow$ & F@.05$\uparrow$ & LPIPS$\downarrow$ & PSNR$\uparrow$ & SSIM$\uparrow$ \\
\midrule
GPT-6 Astra$^\dagger$ & 0.094 & 39.19 & 74.98 & 0.532 & 12.83 & 0.438 \\
\midrule
\ours & \textbf{0.086} & \textbf{45.54} & \textbf{78.01} & \textbf{0.507} & \textbf{14.38} & \textbf{0.475} \\
\bottomrule
\end{tabular}
\caption{\textbf{Comparison on the NYC apartment~\cite{zipnerf,smerf} (video).}
Mean over the five rooms, scored at 555 held-out frames.
Geometry is scored against Pi3X depth.
$^\dagger$Run at high effort, with Pi3X and SAM~3 as tools. Best in \textbf{bold}.}
\label{tab:nyc}
\end{table}

\subsection{Experimental Results}\label{sec:rq3}
We evaluate whether \ours builds more faithful scenes than prior systems from single photos and videos.

\subsubsection{Single Photo: HARMONY300}\label{sec:cmp_single}
\emph{Setup.}
We compare with HARMONY~\cite{harmony} and six other methods, using the numbers reported in the HARMONY paper (\cref{tab:harmony}).\looseness=-1

\noindent \emph{Result.}
\ours has the lowest geometry and appearance error: 0.039 CD and 91.89 F@0.1, against 0.049 and 89.82 for HARMONY, the best prior system, and an LPIPS of 0.395 against 0.563.

\subsubsection{Video: BVB}\label{sec:cmp_bvb}
\emph{Setup.}
We compare with BVB's reference harness on the same 19 scenes, using its released results; it runs GPT-6.1 Sol at extra-high effort (\cref{tab:bvb}).
The geometry and appearance agent of \ours run GPT-6.1 Sol at high effort, and each scene stays within BVB's budget of \$3.

\noindent \emph{Result.}
\ours raises LS from 89.37 to 92.33 and is higher in 17 of the 19 scenes.
Both Layout and Motion improve, by 3.3 and 2.7 points, so the gain comes from the room layout as well as from the whole clip.
The gain is largest on ScanNet, 4.5 points, where the reference harness scores lowest.\looseness=-1

\subsubsection{Video: NYC Apartment}\label{sec:nyc}
\emph{Setup.}
We build this benchmark from the videos of the NYC apartment of Zip-NeRF~\cite{zipnerf,smerf}, one for each of five rooms: office, living room, bedroom, kitchen with dining area, and music room.
In each room, about one frame in five is an input, 17 to 56 per room and 142 in total, and the other 555 frames are held out for scoring.
Each method receives the input frames, the cameras and point cloud that Pi3X~\cite{pi3} predicts for the room, and SAM~3~\cite{sam3} as a tool, and must build an editable Blender room with geometry, lights and textures (\cref{tab:nyc}).
The baseline is GPT-6 Astra at high effort, which builds, renders, inspects and repairs the room by itself.
\ours uses GPT-6 Astra at high effort for the geometry, with at most five refinement rounds, and GPT-6.1 Sol for the appearance.
We render each scene with Blender Cycles at every held-out camera.

\noindent \emph{Result.}
\ours is better than GPT-6 Astra on every metric: it raises F@.02 from 39.19 to 45.54 and lowers AbsRel from 0.094 to 0.086, and its renders are closer to the held-out frames, with a PSNR of 14.38\,dB against 12.83\,dB.
The gain holds in each room for most metrics; the bottom row of \cref{fig:qual} and \cref{fig:supp_nyc} show examples.

\begin{table}[t]
\centering\scriptsize
\setlength{\tabcolsep}{2pt}\renewcommand{\arraystretch}{0.9}
\begin{tabular}{@{}lccccc@{}}
\toprule
 & & \multicolumn{2}{c}{Simple} & Complex & \\
\cmidrule(lr){3-4}\cmidrule(lr){5-5}
Frames shown & \#Frames & CD (cm)$\downarrow$ & Accuracy (\%)$\uparrow$ & CD (cm)$\downarrow$ & Cost (\$)$\downarrow$ \\
\midrule
Random & 2 & 1.51 & 57 & 7.03 & 0.38 \\
Pixel coverage only & 2 & 1.37 & 61 & 6.79 & 0.38 \\
Top proposals & 1 & 1.19 & 50 & 5.86 & \textbf{0.31} \\
Top proposals & 2 & 1.26 & 61 & 5.62 & 0.39 \\
\midrule
Agent picks (\ours) & 2.8 & \textbf{0.87} & \textbf{65} & \textbf{5.00} & 0.50 \\
\bottomrule
\end{tabular}\vspace{-4pt}
\caption{\textbf{Ablation on frame selection.}
The variants differ only in the frames that the geometry agent sees when it repairs an object.
\#Frames: frames shown per object, on average.
CD before repair: 4.48\,cm (Simple) and 5.74\,cm (Complex).
Cost: dollars per object.}
\label{tab:views}
\end{table}

\begin{table}[t]
\centering\scriptsize
\renewcommand{\arraystretch}{0.9}
\begin{tabular}{@{}lc@{}}
\toprule
\textit{(a) Find} & Detection rate (\%)$\uparrow$ \\
\midrule
LiteReality-Agent-style~\cite{literealityagent} & 77 \\
\midrule
Photo and render side by side & 84 \\
\quad + boundary overlay & 86 \\
\quad + depth difference & 89 \\
\quad + X-Ray (both) & 94 \\
\quad + X-Ray (both) + pose solver & \textbf{98} \\
\bottomrule
\end{tabular}

\vspace{5pt}
{\setlength{\tabcolsep}{2.5pt}\begin{tabular}{@{}lcccc@{}}
\toprule
 & \multicolumn{2}{c}{Simple} & Complex & \\
\cmidrule(lr){2-3}\cmidrule(lr){4-4}
\textit{(b) Repair} & CD (cm)$\downarrow$ & Accuracy (\%)$\uparrow$ & CD (cm)$\downarrow$ & Cost (\$)$\downarrow$ \\
\midrule
LiteReality-Agent-style~\cite{literealityagent} & 3.34 & 16 & 5.06 & 0.35 \\
\midrule
Photo, render and depth difference & 1.92 & 30 & 3.75 & 0.22 \\
\quad + boundary overlay (= X-Ray) & 1.71 & 45 & 3.81 & 0.23 \\
\quad + X-Ray + pose solver & \textbf{1.20} & \textbf{63} & \textbf{3.63} & \textbf{0.21} \\
\bottomrule
\end{tabular}}\vspace{-4pt}
\caption{\textbf{Ablation on X-Ray.}
Indented rows add the listed feedback to the first row of each block; \ours uses the last row.
(a)~Simple cases only. (b)~CD before repair: 6.40\,cm (Simple) and about 8.4\,cm (Complex). Cost: dollars per object.}
\label{tab:xray}\vspace{-3pt}
\end{table}

\subsection{Ablation: Feedback}\label{sec:ablfeedback}

All ablations share one protocol.
We take a reconstructed scene as the ground truth, inject a known error, and let each variant repair it; the variants see the same cases and differ only in the part under test.
\emph{Simple} cases have only a wrong pose or size (for lights, a wrong power); in \emph{complex} cases the shape is also wrong or the object is missing (for lights, the lights are spatially moved).
Unless stated otherwise, we report the CD between the repaired and the true mesh, Accuracy, the share of objects whose CD after repair is below 1\,cm, and the dollar cost of model calls.
\Cref{sec:supp_ablation} describes how the cases are exactly built and scored.\looseness=-1

\paragraph{Frame proposals.}\label{sec:ablframes}
We test which frames of a video the geometry agent should see when it repairs an object.

\noindent \emph{Setup.}
We use videos of two rooms from the dataset of LiteReality-Agent~\cite{literealityagent}, an office and a kitchen, and inject an error into one of 23 floor-standing pieces of furniture at a time (\cref{tab:views}).
There are 46 simple cases and 22 complex ones, in which the mesh is also replaced by the mesh of the same object from another reconstruction.
The agent sees the X-Ray of the object on the chosen frames and repairs it in up to three edits of its position, rotation and size.
\emph{Random} shows two random frames that contain the object, and \emph{Pixel coverage only} the two frames in which the object appears largest.
\emph{Top proposals} shows the first one or two of our frame proposals (\cref{sec:check}).
In \emph{Agent picks}, as in \ours, the agent sees the ranked proposals and chooses the frames itself.\looseness=-1

\noindent \emph{Result.}
Letting the agent pick among the ranked proposals gives the most accurate repairs: in the simple cases, CD after repair falls from 1.51\,cm with random frames to 0.87\,cm (4.48\,cm before repair), and in the complex cases from 7.03\,cm to 5.00\,cm.
The top proposals alone (CD=1.26\,cm) already beat random frames (CD=1.51\,cm) and pixel coverage (CD=1.37\,cm) in CD.

\paragraph{X-Ray.}
We test whether the two parts of X-Ray, the depth difference and the boundary overlay, help the geometry agent find and repair an error.

\noindent \emph{Setup.}
We inject an error into one HARMONY300 object in one photo, in 100 simple and 80 complex cases (\cref{tab:xray}).
We run two tests.
In \emph{find}, on the simple cases, the agent must name the kind and direction of the error; the detection rate is the share of cases in which it names both correctly.
In \emph{repair}, the agent corrects the object in up to three edits.
As a baseline in both tests, we reproduce the feedback of LiteReality-Agent~\cite{literealityagent}: the render beside the photo with the object's box, its depth probes and its critic.

\noindent \emph{Result.}
Each part of X-Ray helps the agent find errors, and the two together help most: the detection rate rises from 84\% with the photo and the render alone to 86\% with the boundary overlay, 89\% with the depth difference, 94\% with both, and 98\% with the pose solver's fit as well.
In the simple repairs, the boundary overlay lowers CD from 1.92\,cm to 1.71\,cm and the pose solver's fit to 1.20\,cm (6.40\,cm before repair), raising accuracy from 30\% to 63\%.
In the complex repairs, the variants are close (3.63 to 3.81\,cm), and the full feedback with the pose solver's fit is the most accurate.
The LiteReality-Agent-style baseline is the least accurate in both tests.\looseness=-1

\begin{table}[t]
\centering\scriptsize
\setlength{\tabcolsep}{3pt}\renewcommand{\arraystretch}{0.9}
\begin{tabular}{@{}lccc@{}}
\toprule
Method & CD (cm)$\downarrow$ & Error reduction (\%)$\uparrow$ & Cost (\$)$\downarrow$ \\
\midrule
LiteReality-Agent-style~\cite{literealityagent} & 3.05 & 34 & 0.46 \\
\midrule
Geometry agent, 1 round & 3.40 & 26 & 0.22 \\
Geometry agent, 4 rounds & 3.11 & 32 & 0.54 \\
Pose solver only & 1.25 & 73 & \textbf{0.00} \\
Pose solver + agent check (\ours) & \textbf{1.11} & \textbf{76} & 0.18 \\
\bottomrule
\end{tabular}
\vspace{-2.5mm}
\caption{\textbf{Ablation on the pose solver.}
Over the 144 moved objects (CD 4.59\,cm before repair). Cost: dollars per image. The light-power solver is ablated in \cref{sec:supp_abllight}.}
\label{tab:ablation}\vspace{-3mm}
\end{table}

\subsection{Ablation: Refinement}\label{sec:ablrefine}

\paragraph{Pose solver.}
We test whether the pose solver sets poses more accurately than the geometry agent's trial and error.

\noindent \emph{Setup.}
We take 48 HARMONY300 images with four objects each, move or turn three of the objects and leave the fourth untouched (\cref{tab:ablation}).
In \emph{LiteReality-Agent-style}, the agent sets the poses from the feedback of LiteReality-Agent~\cite{literealityagent}.
In \emph{geometry agent}, it corrects the poses from boundary overlays in one round or in up to four rounds.
\emph{Pose solver only} applies the solver's fit directly, and in \emph{pose solver + agent check}, as in \ours, the agent accepts or rejects each fit.
We report the error reduction, $1-\mathrm{CD}_\text{after}/\mathrm{CD}_\text{before}$ with CD averaged over the moved objects, that is, the share of the injected error that a method removes.
An object counts as worse if its CD grows by more than 0.5\,cm.

\noindent \emph{Result.}
The agent alone removes 26\% of the error in one round and 32\% in four, at \$0.22 and \$0.54 per image, and LiteReality-Agent-style edits remove 34\%.
The pose solver raises this to 73\% at no model cost.
Adding the agent's check, at \$0.18 per image, raises it to 76\% and leaves no object worse than before, where the solver alone leaves 6 of the 144 moved objects worse and harms 16 of the 48 untouched ones.\looseness=-1

\paragraph{Light-power solver.}
We change the lights of 48 HARMONY300 scenes and let each method set only the light powers; \cref{sec:supp_abllight} gives the full setup.
When only the powers are wrong, the solver matches the target as well as the true powers do (LPIPS 0.0178 against 0.0177) and recovers them almost exactly: its power error, the mean $|\log_2(\text{estimated}/\text{true power})|$, is 0.03, \ie, about 2\% off.
Four rounds of the appearance agent reach only an LPIPS of 0.0263 and a power error of 0.47 (about 1.4$\times$ off), are worse than the solver in all 48 scenes and cost \$0.07 per scene; the solver needs no model call.
With misplaced lights, the solver is still better in 42 of the 48 scenes (LPIPS 0.076 against 0.081).

\section{Conclusion}\label{sec:conclusion}
\vspace{-1mm}
We studied why frontier coding agents still fall short in Real2Sim reconstruction.
In a naive feedback--refinement loop, the agent is not shown what is wrong, so it skips objects and stops while errors remain, and it sets poses and light powers by trial and error.
\ours addresses both problems: priority queues, frame proposals and X-Ray show the agent which objects to inspect and how they differ from the input, and solvers fit the poses and light powers.
\ours is more accurate than prior systems on single photos and videos, and also works on casual RGB videos without depth.
More broadly, a harness should show the agent clearly what is wrong and leave to code what code does reliably.
We discuss the limitations in \cref{sec:limitations}.

{
    \small
    \bibliographystyle{ieeenat_fullname}
    \bibliography{main}
}

\clearpage
\appendix
\crefname{appendix}{Sec.}{Secs.}
\Crefname{appendix}{Section}{Sections}
\crefname{subappendix}{Sec.}{Secs.}
\Crefname{subappendix}{Section}{Sections}
\maketitlesupplementary
This supplement is organized as follows.
\cref{sec:supp_qual} shows more qualitative results on HARMONY300 and the NYC apartment.
\cref{sec:supp_impl} gives the implementation details of the three stages of \ours, initialization, geometry refinement and appearance refinement, with their pseudocode.
\cref{sec:supp_ablations} gives additional experiments: the light-power solver ablation, ablations of X-Ray and the two solvers on whole scenes, the geometry after each refinement round on the NYC apartment, the comparison of \ours with a pure agent in quality and tokens, experiments with different agent models, and the details of the experiments.
\cref{sec:limitations} discusses the limitations.

\section{More qualitative results}
\label{sec:supp_qual}

\begin{figure*}[t]
\centering\footnotesize
\setlength{\tabcolsep}{1pt}\renewcommand{\arraystretch}{0.9}
\begin{tabular}{@{}ccc@{}}
Input photo & HARMONY~\cite{harmony} & \ours \\
\includegraphics[width=0.326\textwidth]{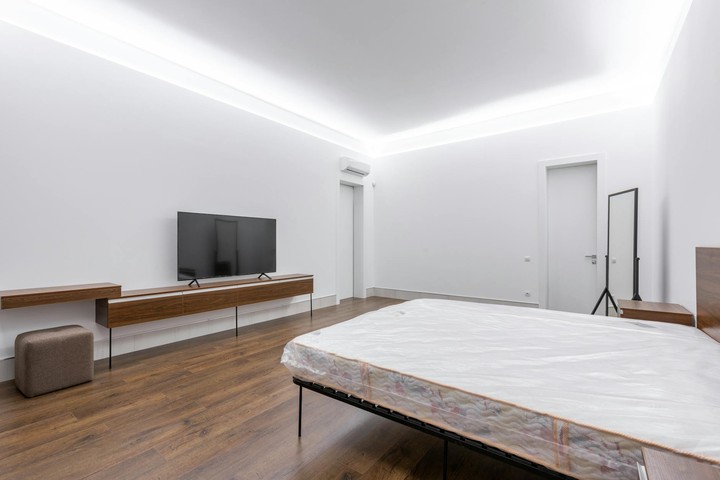} & \includegraphics[width=0.326\textwidth]{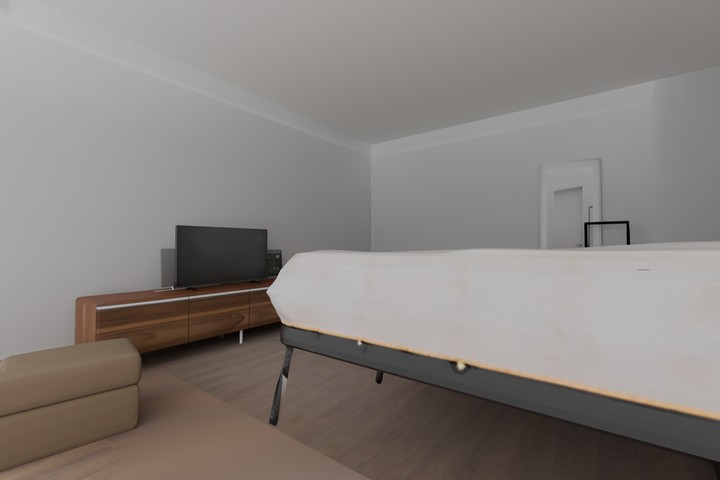} & \includegraphics[width=0.326\textwidth]{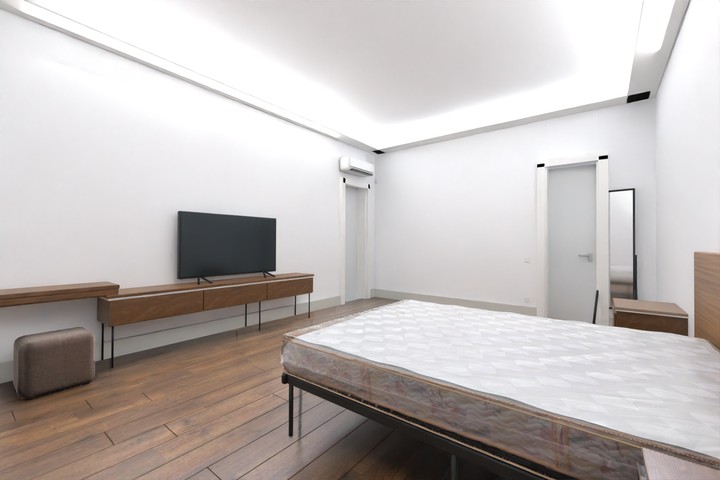} \\
\includegraphics[width=0.326\textwidth]{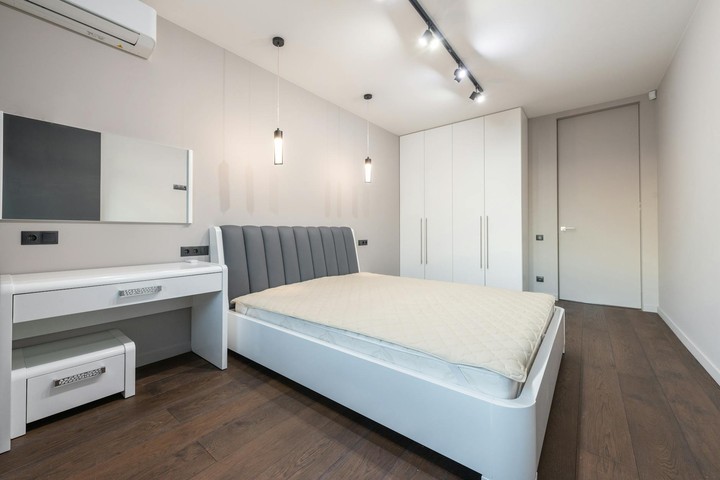} & \includegraphics[width=0.326\textwidth]{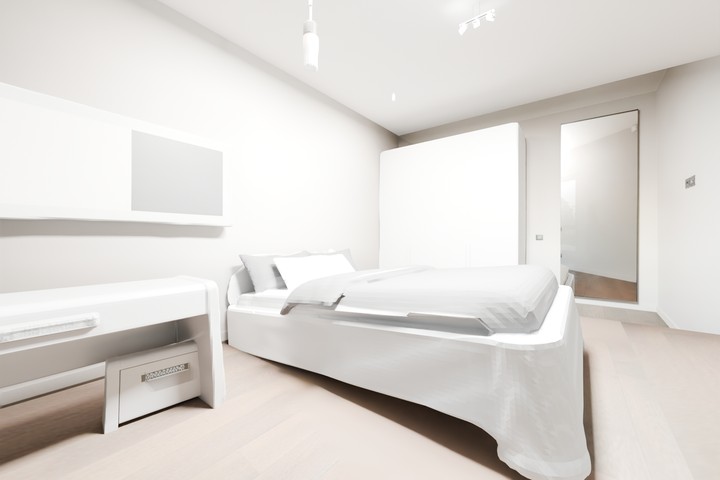} & \includegraphics[width=0.326\textwidth]{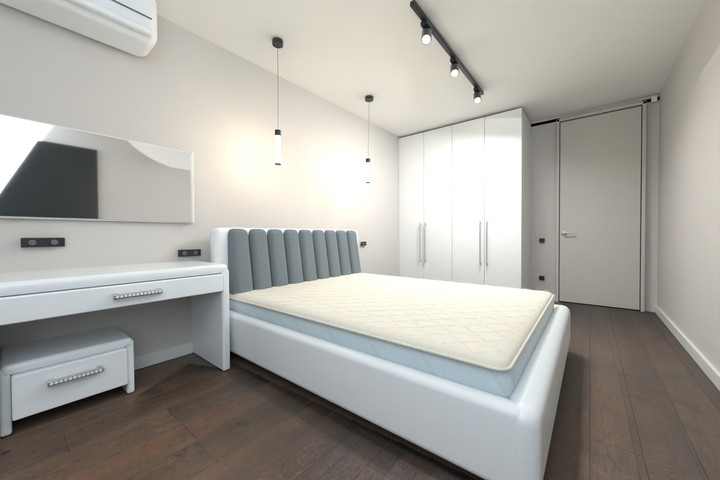} \\
\includegraphics[width=0.326\textwidth]{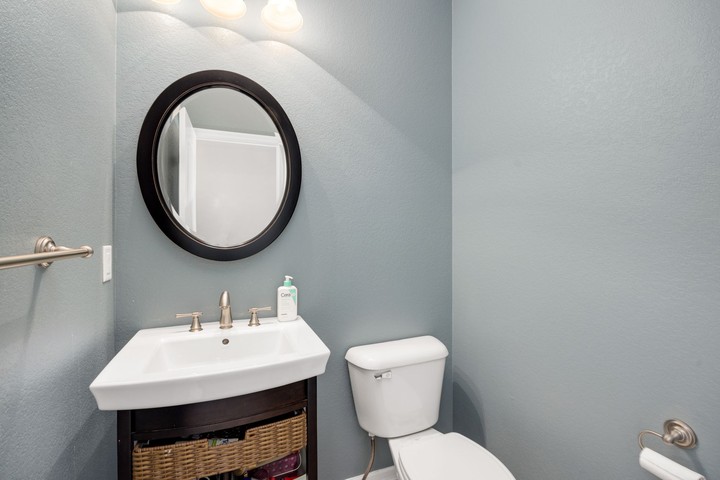} & \includegraphics[width=0.326\textwidth]{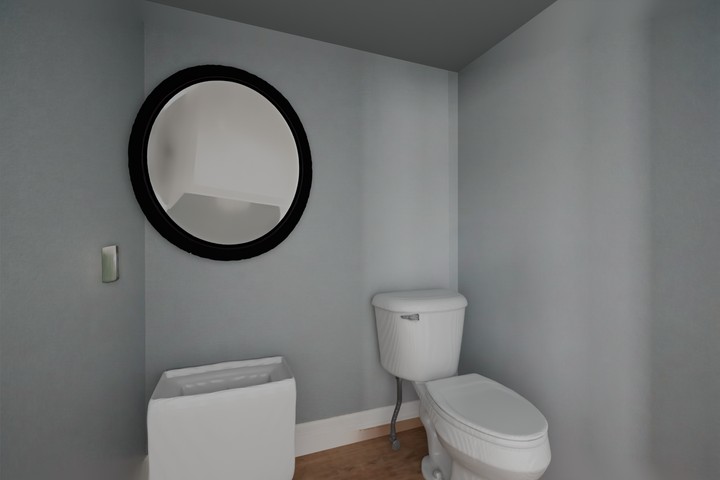} & \includegraphics[width=0.326\textwidth]{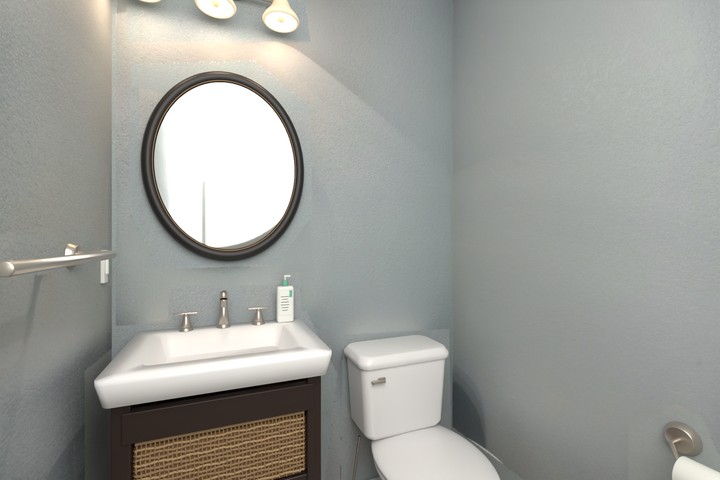} \\
\includegraphics[width=0.326\textwidth]{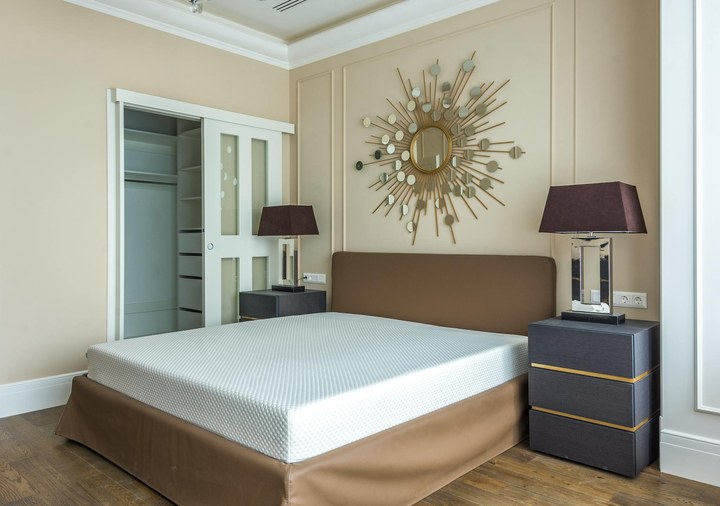} & \includegraphics[width=0.326\textwidth]{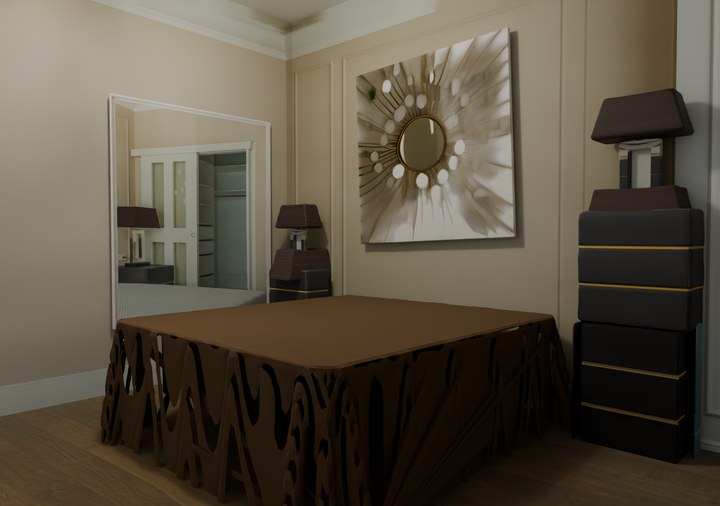} & \includegraphics[width=0.326\textwidth]{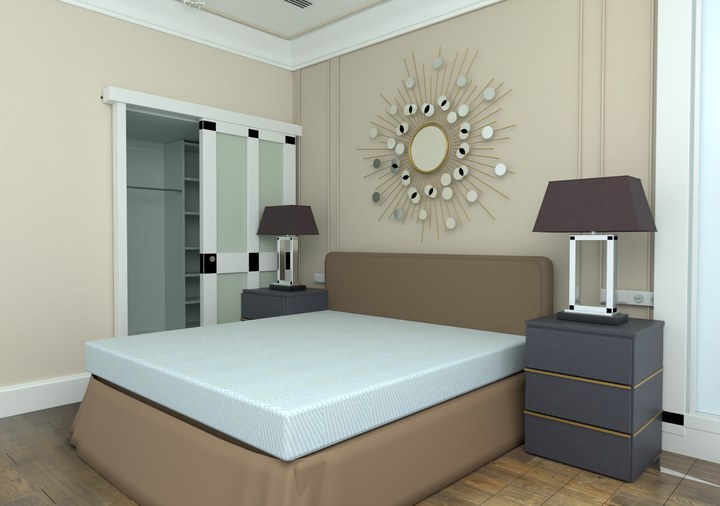} \\
\includegraphics[width=0.326\textwidth]{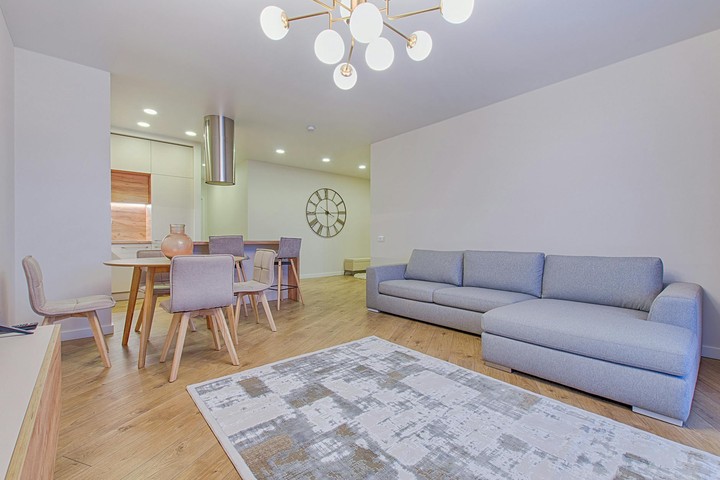} & \includegraphics[width=0.326\textwidth]{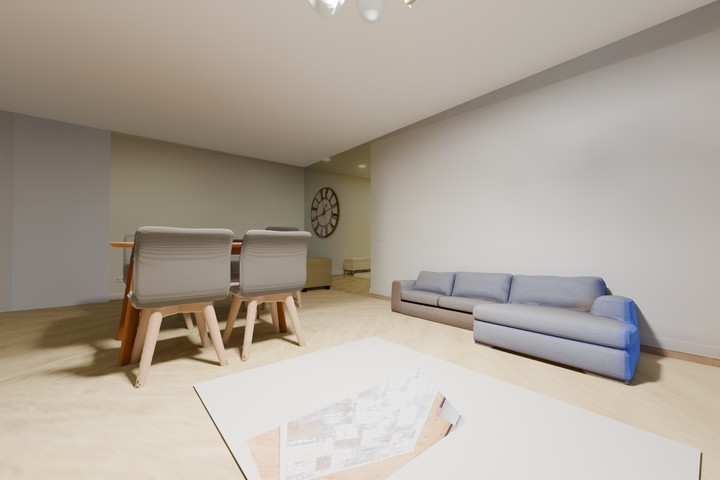} & \includegraphics[width=0.326\textwidth]{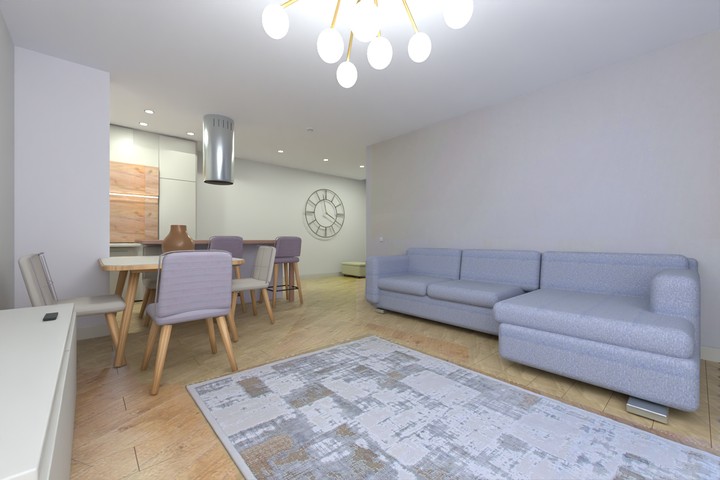} \\
\end{tabular}
\caption{\textbf{More qualitative comparisons on HARMONY300.}
HARMONY: its released render; \ours: render at the input camera. Three scenes of the medium split (bedroom\_74, bedroom\_82, bathroom\_01) and two of the complicated split.}
\label{fig:supp_qual}
\end{figure*}

\begin{figure*}[t]
\centering\footnotesize
\setlength{\tabcolsep}{1pt}\renewcommand{\arraystretch}{0.9}
\definecolor{nycred}{RGB}{228,36,36}
\definecolor{nycgreen}{RGB}{24,172,72}
\tikzset{
  nycbox/.style={line width=0.9pt, line join=miter},
  nycframe/.style={nycbox, draw=white, dash pattern=on 2.6pt off 1.8pt, preaction={draw=black, draw opacity=0.4, line width=1.5pt, solid}},
  nycastra/.style={nycbox, draw=nycred},
  nycours/.style={nycbox, draw=nycgreen},
}
\newcommand{\nycimg}[3]{\begin{tikzpicture}
  \node[anchor=south west, inner sep=0] (im) {#1};
  \begin{scope}[x={(im.south east)}, y={(im.north west)}]
    \foreach \xa/\ya/\xb/\yb in {#3} {\draw[#2] (\xa,{1-\ya}) rectangle (\xb,{1-\yb});}
  \end{scope}
\end{tikzpicture}}
\newcommand{\nycrow}[4]{\nycimg{#1}{nycframe}{#4} & \nycimg{#2}{nycastra}{#4} & \nycimg{#3}{nycours}{#4} \\}
\begin{tabular}{@{}ccc@{}}
Held-out frame & GPT-6 Astra & \ours \\
\nycrow{\includegraphics[width=0.326\textwidth]{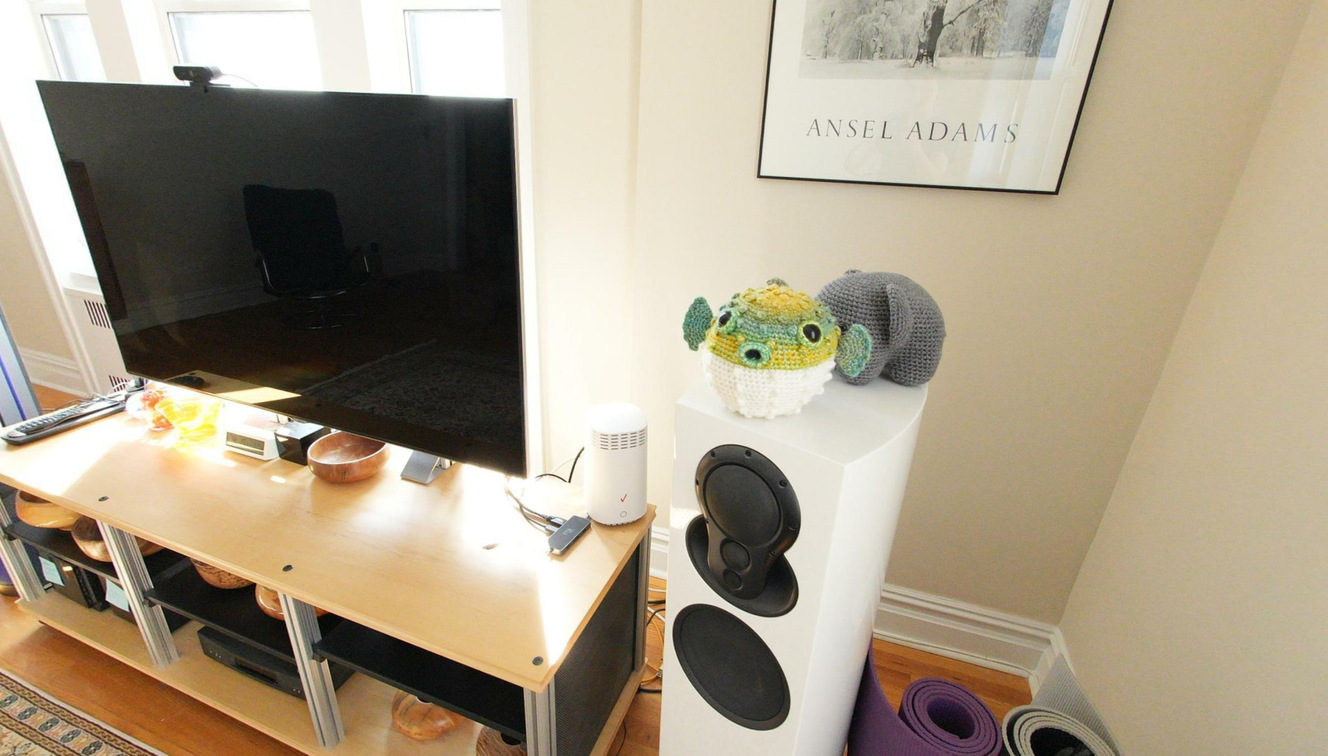}}{\includegraphics[width=0.326\textwidth]{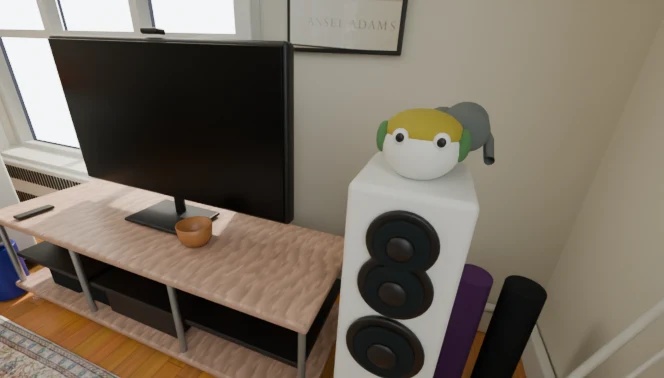}}{\includegraphics[width=0.326\textwidth]{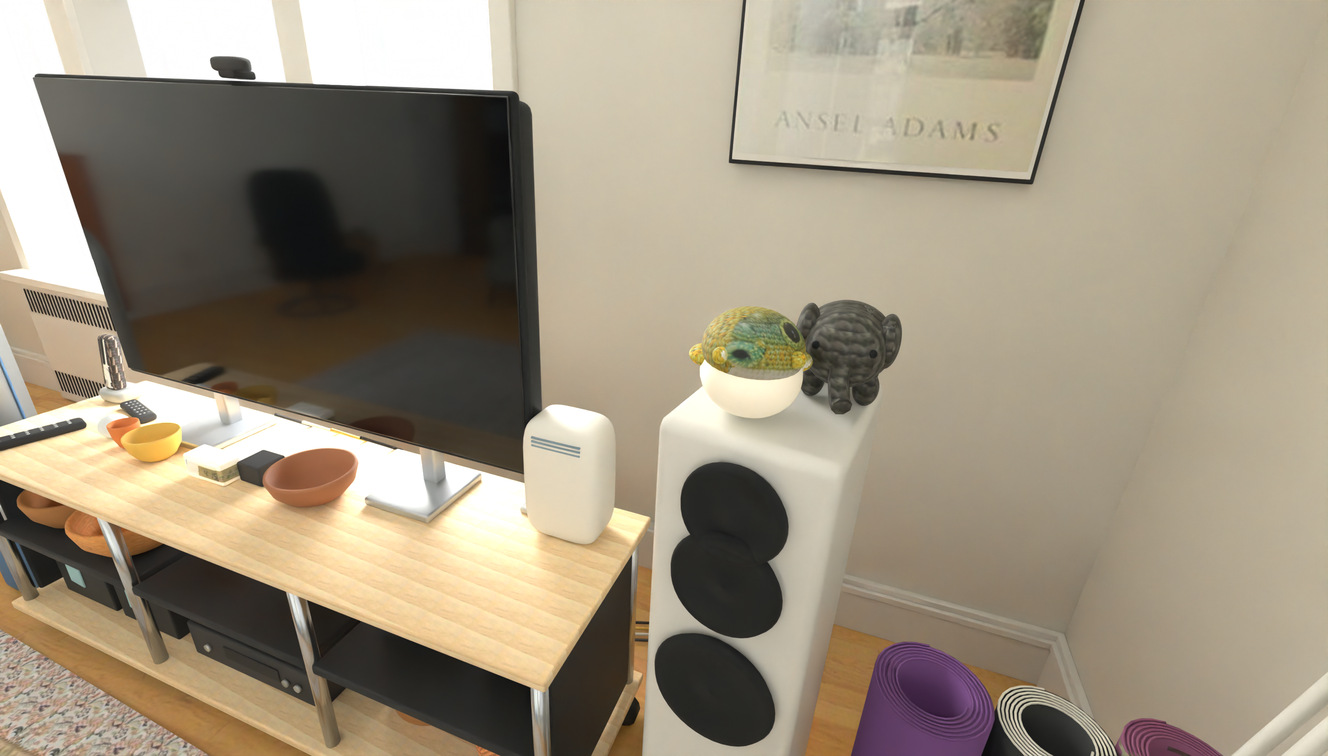}}{0.55/0.01/0.82/0.27, 0.01/0.46/0.49/0.80}
\nycrow{\includegraphics[width=0.326\textwidth]{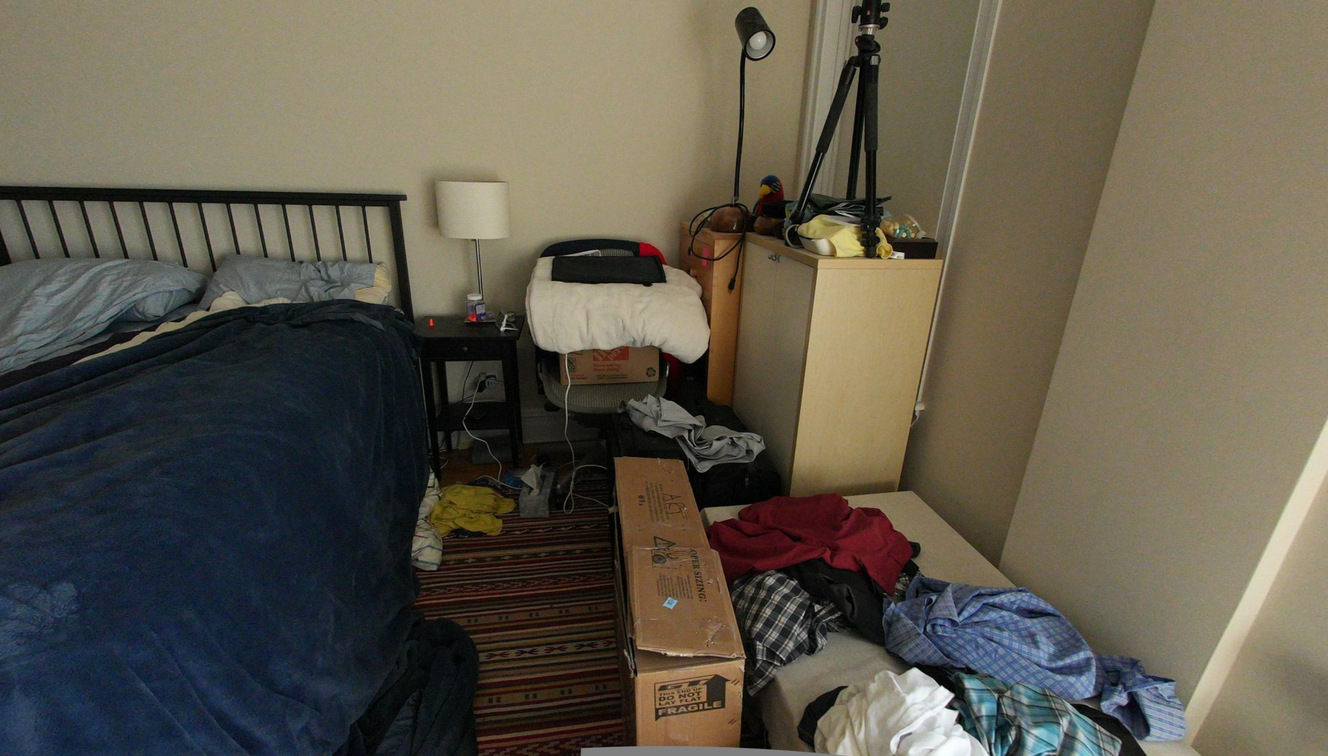}}{\includegraphics[width=0.326\textwidth]{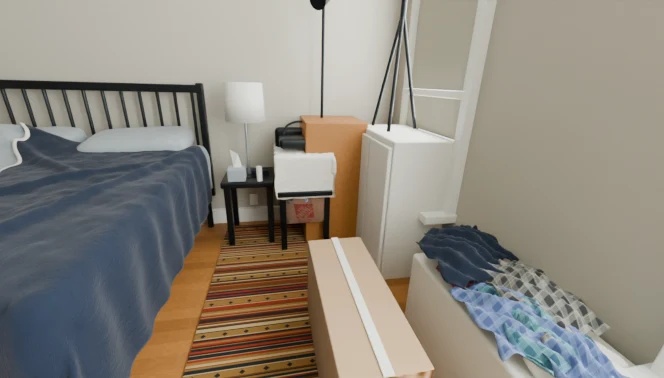}}{\includegraphics[width=0.326\textwidth]{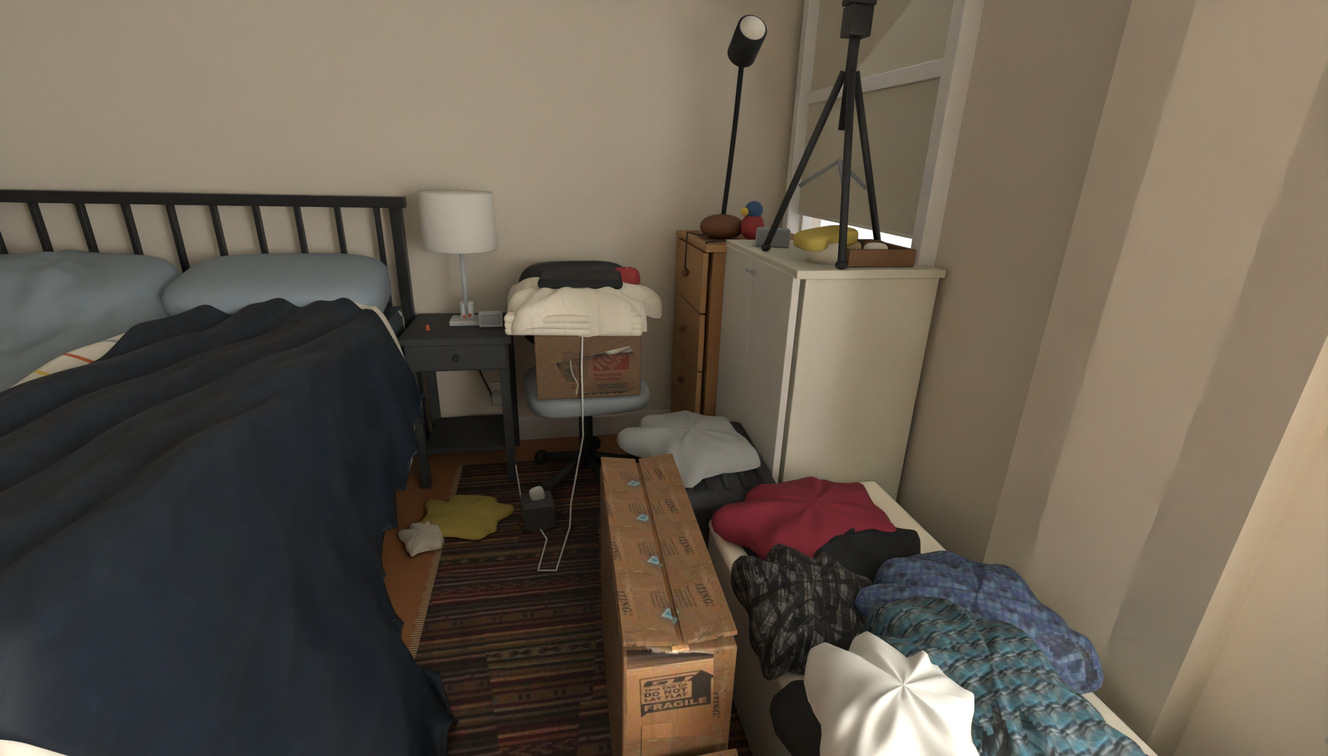}}{0.45/0.58/0.57/0.99, 0.58/0.62/0.90/0.98}
\nycrow{\includegraphics[width=0.326\textwidth]{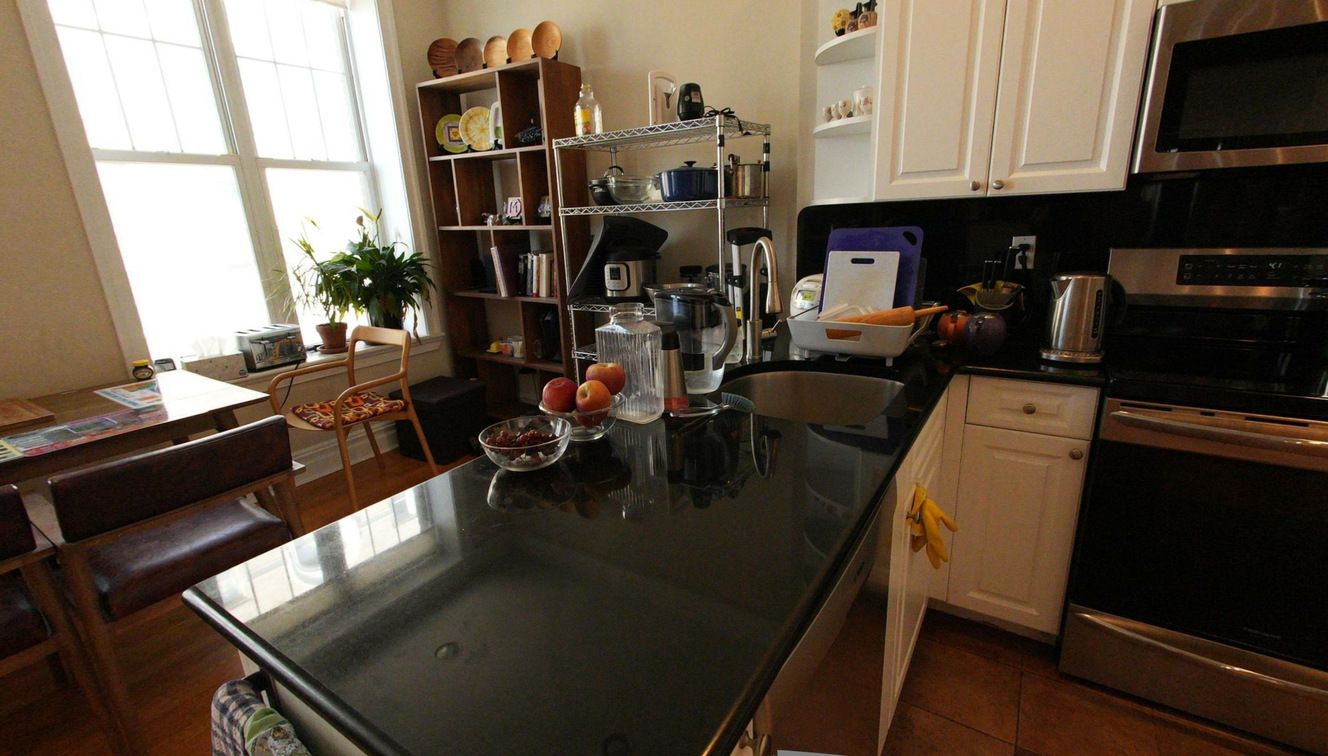}}{\includegraphics[width=0.326\textwidth]{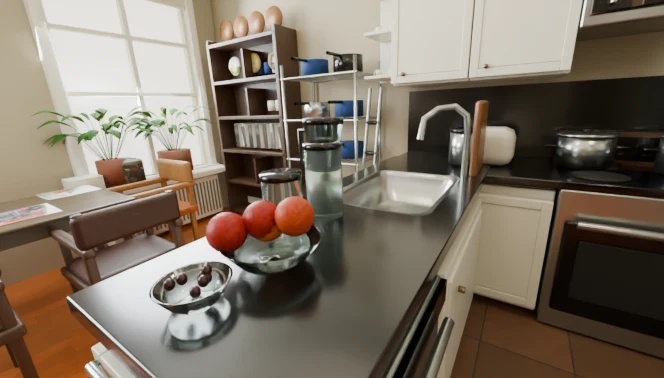}}{\includegraphics[width=0.326\textwidth]{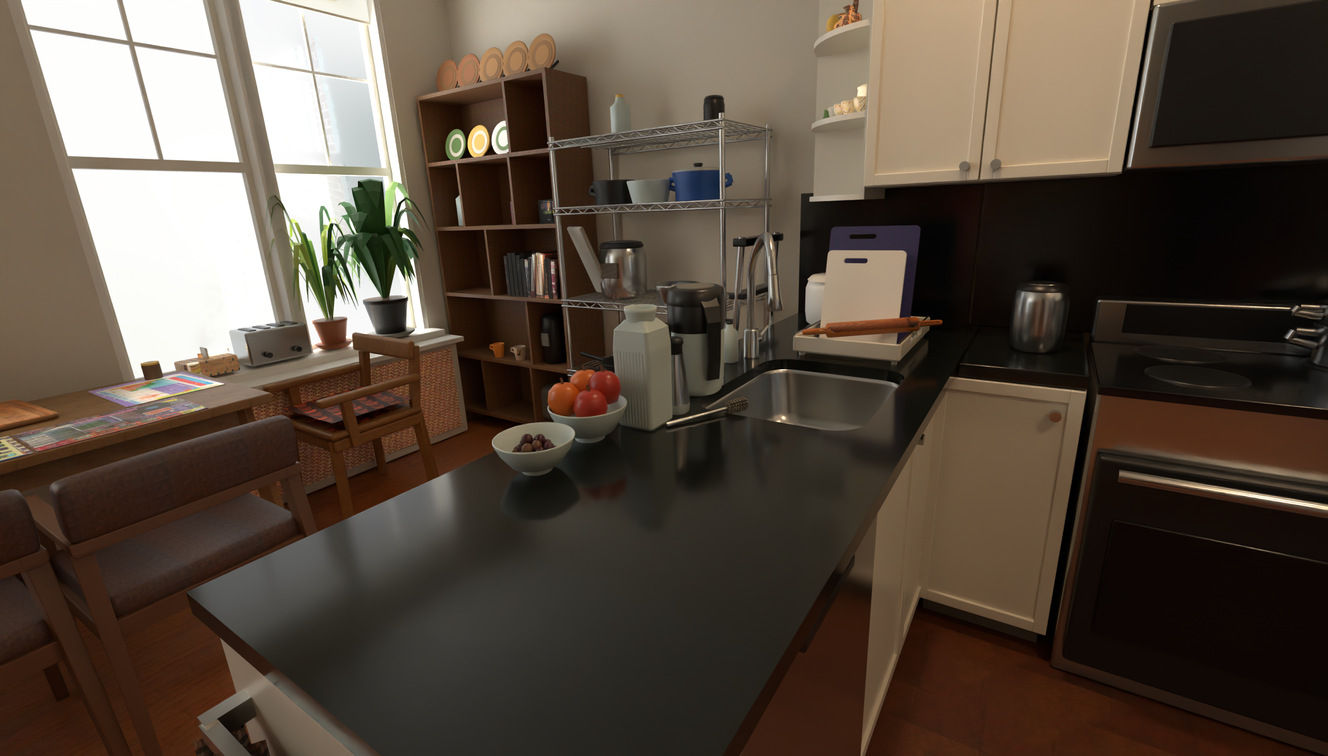}}{0.21/0.45/0.50/0.86, 0.59/0.27/0.86/0.50}
\nycrow{\includegraphics[width=0.326\textwidth]{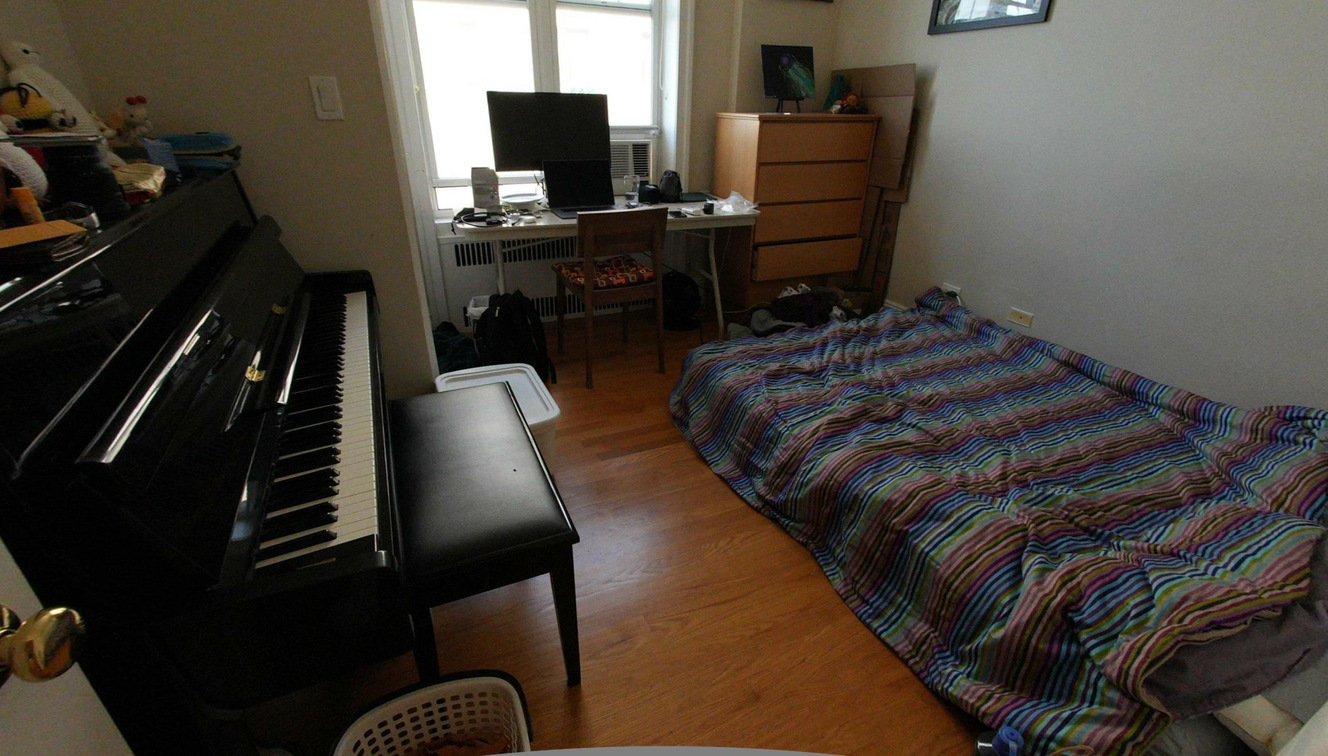}}{\includegraphics[width=0.326\textwidth]{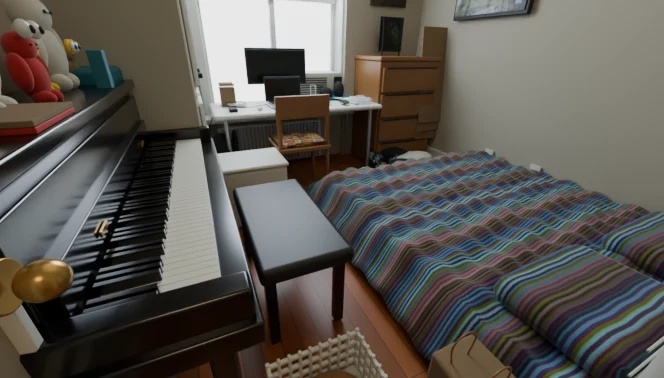}}{\includegraphics[width=0.326\textwidth]{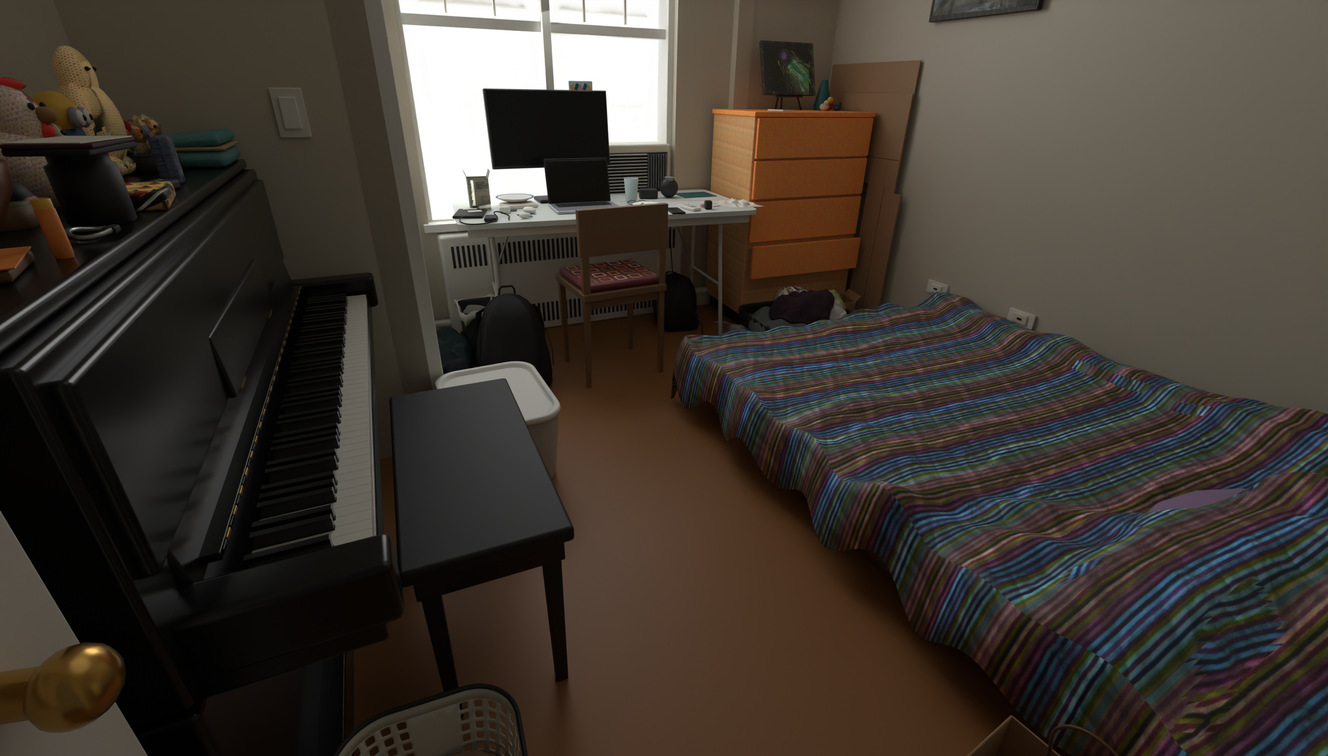}}{0.32/0.11/0.57/0.42, 0.29/0.46/0.50/0.92}
\nycrow{\includegraphics[width=0.326\textwidth]{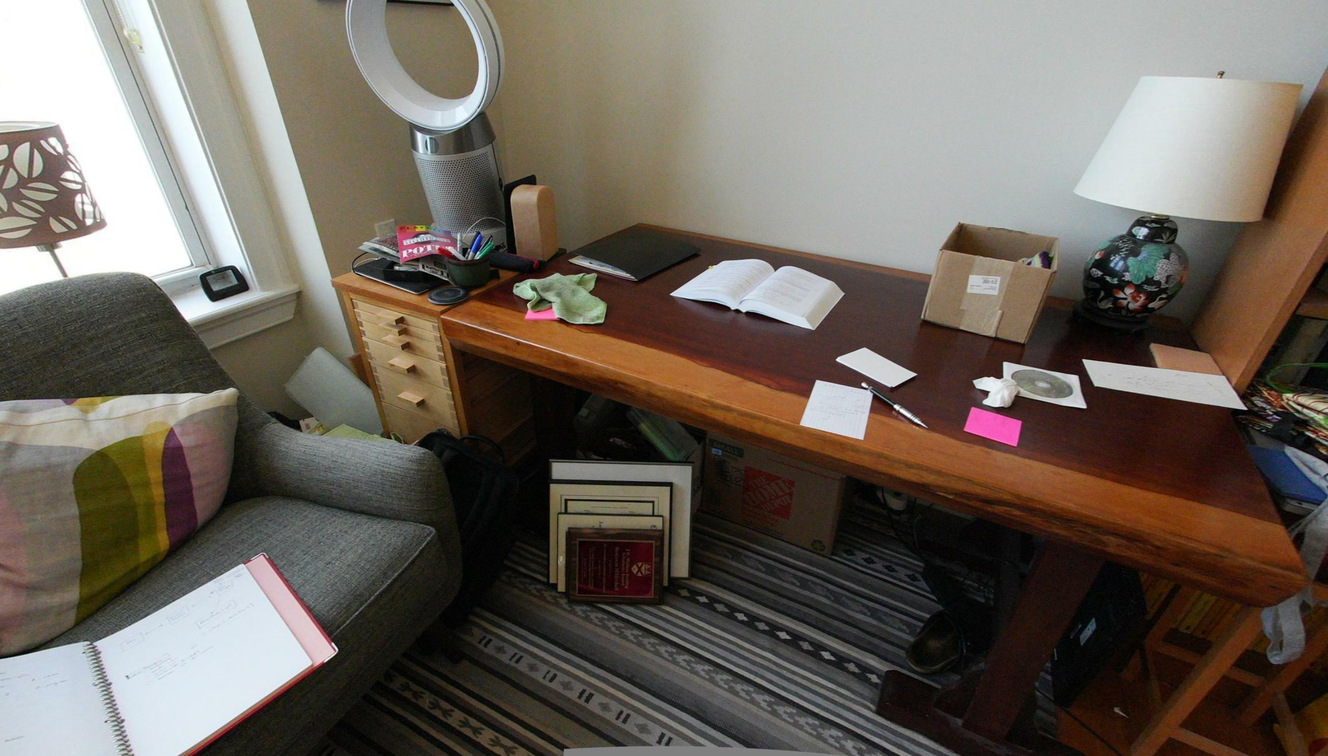}}{\includegraphics[width=0.326\textwidth]{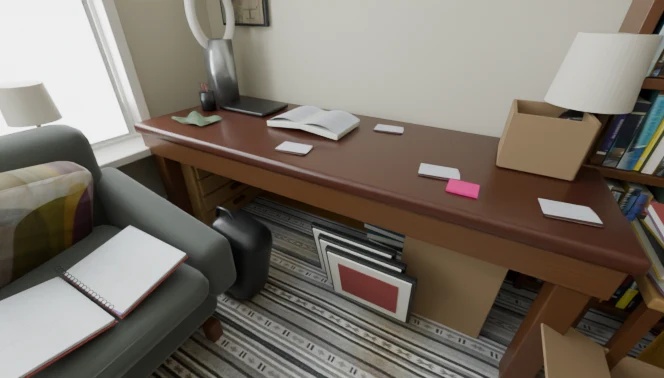}}{\includegraphics[width=0.326\textwidth]{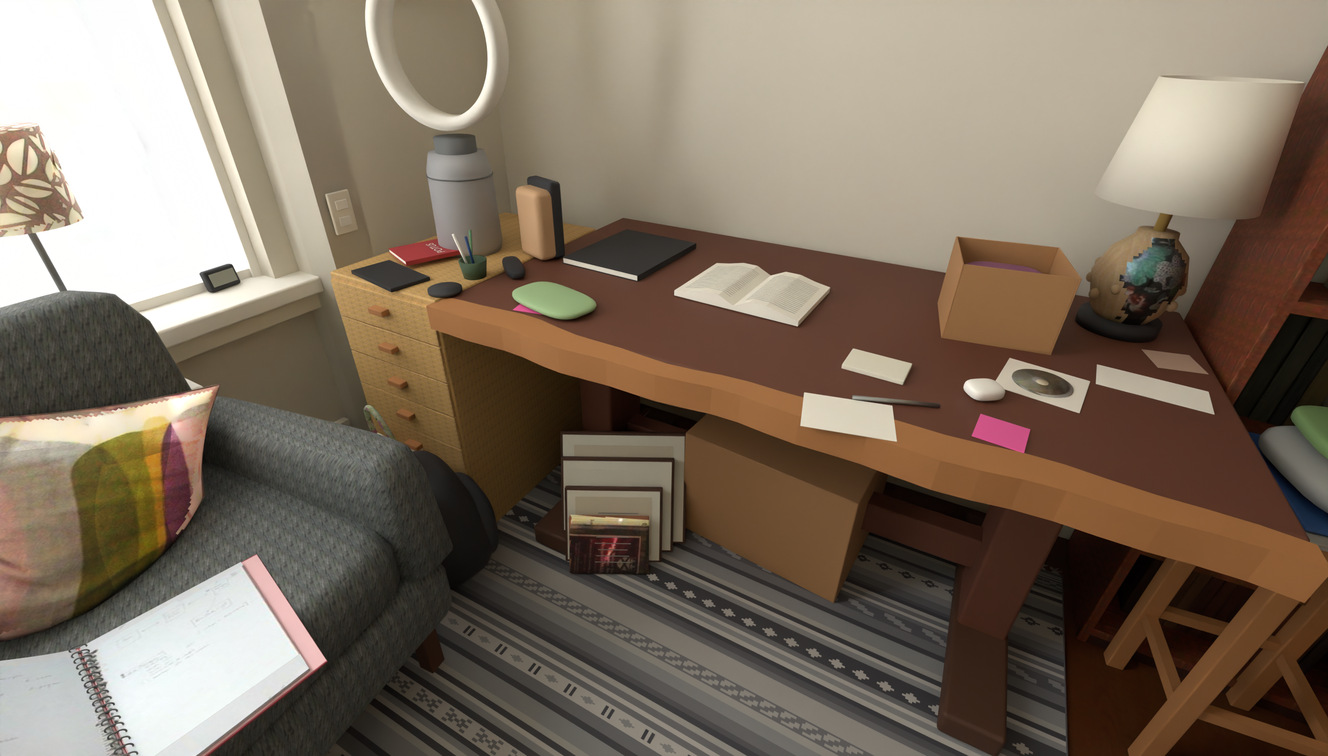}}{0.24/0.32/0.36/0.63, 0.79/0.05/0.99/0.47}
\end{tabular}
\caption{\textbf{Qualitative comparison on the five rooms of the NYC apartment~\cite{zipnerf,smerf}.}
Each row shows one held-out frame of one room and the scenes of GPT-6 Astra (with Pi3X and SAM~3) and of \ours rendered at its camera.
The layout and the objects of \ours are closer to the frame.
White dashed boxes mark regions where the scenes differ most from the frame; the same regions are boxed in red for GPT-6 Astra and in green for \ours.}
\label{fig:supp_nyc}
\end{figure*}

\cref{fig:supp_qual} shows five more HARMONY300 scenes. \cref{fig:supp_nyc} shows the videos of the five rooms of the NYC apartment of Zip-NeRF~\cite{zipnerf,smerf}, each reconstructed from 17 to 56 of its frames.
We compare \ours with GPT-6 Astra, which gets the same frames, the same Pi3X points and cameras and SAM~3, but not our harness.

\section{Implementation details}
\label{sec:supp_impl}
This section follows the three stages of the pipeline in \cref{sec:overview}: initialization, geometry refinement and appearance refinement.
\Cref{alg:init,alg:geometry,alg:appearance} give the loop of \ours, in which deterministic code runs the tools and the agent makes the decisions marked \AgentStep.

\subsection{Initialization}
\label{sec:supp_init}

\paragraph{Reference geometry.}
Pi3X~\cite{pi3} takes the input frames $\{I_c\}_{c \in \mathcal{C}}$, a single photo or the frames of a video, and predicts in one world frame the intrinsics $K_c$, the camera-to-world pose $T_c$ and the metric depth $D_c$ of each frame, the \emph{reference depth}.
A pixel $p$ of frame $c$ is lifted to the 3D point $T_c\bigl(D_c(p)\, K_c^{-1} \tilde{p}\bigr)$, where $\tilde{p}$ is $p$ in homogeneous coordinates.
The reference depth is noisy, incomplete and unreliable on glass and mirrors. The agent builds the scene from primitives and assets, and uses the reference to measure positions and sizes and, later, to find errors.

\begin{algorithm}[t]
\caption{\textbf{Initialization} (\cref{sec:supp_init}). \AgentStep marks the decisions of the geometry agent; deterministic code runs the other lines.}
\label{alg:init}
\small
\begin{algorithmic}[1]
\Require frames $\{I_c\}_{c \in \mathcal{C}}$ of a photo or a video
\Ensure scene program $P$, object log $\mathcal{O}$, reference points $\{X_o\}$
\State $\{K_c, T_c, D_c\} \gets \text{Pi3X}(\{I_c\})$
\State \AgentStep $\mathcal{O} \gets$ objects with names, classes, rough sizes and locations, and the frames that show them
\State \AgentStep list walls, floor and ceiling; box a visible part of each in frames from different cameras
\State fit one plane per surface to its SAM~3 points by RANSAC
\State \AgentStep propose the layout; join corners, align heights; \AgentStep accept or revise
\For{$o \in \mathcal{O}$}
  \State \AgentStep box $o$ in frames of its choice
  \State $M_o \gets \text{SAM~3}(\text{class and name of } o, B_o)$ if \cref{eq:mask_accept}; \quad $X_o \gets$ \cref{eq:lift}
\EndFor
\State \AgentStep write $P$ from the shell and $\{X_o\}$; run $P$
\end{algorithmic}
\end{algorithm}

\paragraph{Object log.}
The geometry agent first lists the objects of the room.
For a video, deterministic code shows it a few frames spread over the video and overview sheets of many small frames, and the agent may open any other frame.
For each object, the agent records its name, class, rough size and location, and the frames that show it; this log becomes the object queue of geometry refinement.

\paragraph{Room shell.}
The agent lists the structural surfaces, with one ID for each wall, the floor and the ceiling, and draws a box around a visible part of each surface in frames from different cameras.
In each of these frames, SAM~3~\cite{sam3} is prompted with the class of the surface, such as \emph{wall}, and with the box, and the part of the mask inside the box is lifted to 3D.
The points of one ID, from all its frames, are fitted with one plane by RANSAC~\cite{fischler1981}: a vertical plane through two sampled points for a wall, a horizontal plane for the floor and the ceiling.
A plane is kept if the points of at least two frames from different cameras lie on it.
A wall seen in several frames is fitted once, since its frames share its ID.
The agent then proposes the layout, \ie the end points and the height of each wall.
Deterministic code replaces each wall by its fitted plane, joins neighboring walls at their corners and aligns the walls with the floor and the ceiling; the agent checks the shell drawn over the input frames and accepts or revises it.

\paragraph{Reference points of an object.}
For each object $o$, the agent draws a box $B_o$ around it in frames of its choice.
In each such frame, SAM~3 is prompted with the class and the name of $o$ and returns every instance of that class in the frame.
We pick the instance whose mask $M$ fits the box best, measured by the overlap between the bounding box of the mask and $B_o$, $\mathrm{IoU}(M) = \mathrm{IoU}\bigl(\mathrm{box}(M), B_o\bigr)$.
Two chairs side by side may both fit a box, so the best mask $M_o$ is accepted only if it fits the box and clearly beats the runner-up $M'_o$, and if SAM~3 prompted with the box alone returns the same instance, with mask $M^{B}_o$:
\begin{equation}
\begin{gathered}
  \mathrm{IoU}(M_o) \ge \tau_1, \qquad \mathrm{IoU}(M_o) - \mathrm{IoU}(M'_o) \ge \tau_2, \\
  \mathrm{IoU}\bigl(M_o, M^{B}_o\bigr) \ge \tau_3.
\end{gathered}
  \label{eq:mask_accept}
\end{equation}
The accepted masks of all frames are lifted and pooled into the \emph{reference points} of $o$,
\begin{equation}
  X_o = \bigl\{\, T_c\bigl(D_c(p)\, K_c^{-1} \tilde{p}\bigr) \;:\; p \in M_o \text{ in frame } c \,\bigr\}.
  \label{eq:lift}
\end{equation}
If the points of two frames lie far apart, the two boxes show different objects, and $X_o$ is not used.
The agent may update the object log at any time: when it finds a missing object, or two objects listed as one, it adds or splits entries.

\paragraph{Initial scene program.}
The agent then writes the scene program $P$, a Python script that builds the room shell and one mesh per object in Blender with helpers of our code, such as \texttt{box}, \texttt{place\_asset} and \texttt{furniture\_frame}.
It sets the pose and the size of each object from its reference points $X_o$, and no object is fitted to the reference automatically at this stage.
For a single photo, the agent may also ask for the 3D point under pixels of its choice.
Deterministic code runs $P$ and returns any error to the agent.
The initial scene is therefore rough; its poses are corrected by the pose solver and its shapes by the repairs of \cref{sec:supp_geometry}.

\subsection{Geometry refinement}
\label{sec:supp_geometry}
Geometry refinement runs in rounds.
In each round, deterministic code ranks the two queues and proposes frames; the agent inspects items from the queues with X-Ray on the proposed frames, edits $P$ or calls the pose solver (\cref{alg:geometry}).
Deterministic code rebuilds and checks every revision of $P$, and the agent may roll back to an earlier one.
The refinement stops when the agent finds nothing more to repair or the budget of rounds is spent.

\begin{algorithm}[t]
\caption{\textbf{Geometry refinement} (\cref{sec:supp_geometry}). \AgentStep marks the decisions of the geometry agent; deterministic code runs the other lines.}
\label{alg:geometry}
\small
\begin{algorithmic}[1]
\Require $P$, $\mathcal{O}$, $\{X_o\}$, $\{D_c\}$ from \cref{alg:init}
\Ensure refined scene program $P$
\For{round $r = 1, \dots, r_{\max}$}
  \State $Q_{\mathrm{obj}} \gets \mathcal{O}$, physical errors first
  \State $Q_{\mathrm{reg}} \gets$ regions of \cref{eq:flag}, ranked by $s(R)$ (\cref{eq:region_score})
  \State \AgentStep pick items of $Q_{\mathrm{obj}}$ and $Q_{\mathrm{reg}}$ (all objects for a photo)
  \State X-Ray of each item in its proposed frames (\cref{eq:view})
  \State \AgentStep findings $\mathcal{E}$; add missing objects to $\mathcal{O}$
  \If{$\mathcal{E} = \emptyset$} \textbf{break} \EndIf
  \State \AgentStep edit $P$, or call the pose solver: $T^{*}_o = \arg\min_T E(T)$ (\cref{eq:icp})
  \State report $E(T^{*}_o)$ against $E(T_0)$ and collisions; \AgentStep apply the fit or not
  \State rebuild and check $P$; \AgentStep keep the revision or roll back
\EndFor
\end{algorithmic}
\end{algorithm}

\paragraph{Queue of objects.}
This queue holds every object of the object log.
It puts first the objects with a physical error, such as a computer that floats above its desk or two objects that interpenetrate, which deterministic code finds in the scene; then furniture before equipment and small objects, larger and more visible objects first, and a container before the objects in it.
Repeated objects, such as the books of a shelf, are grouped, and a group is expanded only if it looks wrong.
A single photo shows few objects, so the agent checks all of them in every round; a video shows many more, so the agent checks them in the order of the queue, and the objects most likely to be wrong are seen first.

\paragraph{Queue of unexplained regions.}
This queue ranks the regions where the scene disagrees with the reference depth.
Deterministic code renders the scene depth $\hat{D}_c$ and flags a pixel $p$ when
\begin{equation}
  \bigl|\hat{D}_c(p) - D_c(p)\bigr| > \max\bigl(\tau_a,\; \tau_r\, D_c(p)\bigr),
  \label{eq:flag}
\end{equation}
so that the tolerance grows with the depth noise, which grows with the distance; glass, windows and mirrors are skipped, where the reference is unreliable.
Flagged pixels are grouped into connected regions, separately where the scene lies in front of and behind the reference, and a region $R$ of frame $c$ is scored by
\begin{equation}
  s(R) = v_c \cdot a_R \cdot \min\bigl(r_{50}(R),\, \bar{r}\bigr),
  \label{eq:region_score}
\end{equation}
where $v_c$ is the fraction of frame $c$ with valid reference depth, $a_R$ the region's share of it and $r_{50}(R)$ the median relative depth error over $R$; the cap $\bar{r}$ keeps a few gross errors from outranking every other region.
Each region is tagged with the scene objects it covers. A region where the reference lies in front of the scene shows something in the input that no object of the scene covers, and often points to a missing object.

\paragraph{Frame proposals.}
For each object, deterministic code ranks the frames by
\begin{equation}
  c^{*}_o = \arg\max_{c}\; n_o(c)\, q_c,
  \label{eq:view}
\end{equation}
where $n_o(c)$ is the number of visible pixels of $o$ in frame $c$, discounted when $o$ is cut by the frame border, and $q_c$ the image quality of the frame, which penalizes blur and bad exposure.
The next frames are taken greedily in the same order, but only from cameras far enough from those already taken, so that the agent sees the object from different sides.
The agent inspects an object in the proposed frames by default, and picks another frame only to revisit one that earlier evidence points to.

\paragraph{Inspection with X-Ray.}
X-Ray shows each object in a crop of a proposed frame around its mesh, with the input and the render before and after the last edit, and overlays on the input the object's edges and its signed depth difference (\cref{sec:check}).
For each error, the agent records the object (\texttt{id}), the frames that show it (\texttt{views}) and a description (\texttt{finding}).
After an edit, deterministic code reports which objects changed and which neighbors they touch, and the agent may check them again in the same frames.

\paragraph{Pose solver.}
When an object is misplaced, the agent calls the pose solver, which fits the object to its reference points (\cref{sec:repair}).
Three choices make ICP reliable on furniture.
(i) An object rests on a support, so the agent names the contact face of the object and the support plane, and the solver only shifts the object in that plane, by $(x, y)$, and, if allowed, turns it about the plane's normal by $\psi$.
(ii) ICP stops at the nearest local optimum, so we start it from many poses and keep the best fit.
(iii) A camera sees only one side of an object, so each reference point is matched only to the parts of the mesh that face its camera.
With $T$ the correction, we solve
\begin{equation}
  \min_{x,y,\psi}\; \sum_{(\mathbf{x},\mathbf{y})} \rho\bigl(\mathbf{n}_{\mathbf{y}}^{\top}(T\mathbf{y} - \mathbf{x})\bigr)
  \;+\; \beta \sum_{(\mathbf{x},\mathbf{y})} \rho\bigl(\lVert T\mathbf{y} - \mathbf{x}\rVert\bigr),
  \label{eq:icp}
\end{equation}
where $\mathbf{x} \in X_o$, $\mathbf{y}$ is a nearby mesh sample that faces the camera of $\mathbf{x}$, with normal $\mathbf{n}_{\mathbf{y}}$, and $\rho$ is a robust loss.
A fit needs reference points from at least two frames, and one more frame is held out to check it.
Deterministic code reports whether the fit $T^{*}$ explains the points better than the current pose, $E(T^{*}) < E(T_0)$ with $E$ the objective of \cref{eq:icp}, and whether it creates a collision, and shows the object before and after the fit.
The agent decides whether to apply it; no fit is applied automatically.

\paragraph{Mesh refinement for a single photo.}
For a single photo, when X-Ray shows that an object's shape is wrong, the agent rewrites that object in $P$ and inspects it again from the same views to check the new shape.

\subsection{Appearance refinement}
\label{sec:supp_appearance}
Appearance refinement adds the lights and the materials to the refined geometry: the appearance agent places the lights and the light-power solver fits their powers, and the color of each surface is taken from the input frames (\cref{sec:overview}).

\begin{algorithm}[t]
\caption{\textbf{Appearance refinement} (\cref{sec:supp_appearance}). Lines marked \AgentStep are decisions of the appearance agent; deterministic code runs all other lines.}
\label{alg:appearance}
\small
\begin{algorithmic}[1]
\Require $P$ from \cref{alg:geometry}; frames $\{I_c\}_{c \in \mathcal{C}}$
\Ensure $P$ with lights and materials
\State turn each window pane into a screen that shows the glass of one frame and emits a constant light
\Statex \textit{Lights}
\State fit the powers $\theta_0$ of the lights $L_0$ of $P$ by \cref{eq:light}
\For{each light proposal $i$}
  \State \AgentStep $L_i \gets L_0$ with lights added, moved, retyped, recolored, grouped or set to power 0
  \State fit the powers $\theta_i$ of $L_i$ by \cref{eq:light}
\EndFor
\State \AgentStep pick one $L_i$ with its fitted powers $\theta_i$
\Statex \textit{Materials}
\For{each wall and floor}
  \State \AgentStep pick a sample patch
  \State planar completion: copy the observed texels, tile the patch over the hidden part
\EndFor
\For{each object $o$}
  \State \AgentStep pick a color source and a material type, such as wood or metal
  \State apply it: box-repeat, camera projection, plain color or material
\EndFor
\State de-light each texture by \cref{eq:delight}
\State fit one brightness factor per material over $\mathcal{K}$
\end{algorithmic}
\end{algorithm}

\paragraph{Lights.}
To get a good lighting setup, the appearance agent places the lights, and the light-power solver fits their powers to the input frames (\cref{sec:repair}).
The agent first proposes to add, move, retype or recolor a light and assigns each light to a group.
Then, the solver fits the light powers of the original lights and of each proposal, and the agent picks one of these result as the final lighting setup.
For the solver, it uses \cref{eq:render} to calculate the lighting results ($\hat{I}_c(\theta)$). Then, the solver minimizes
\begin{equation}
\begin{gathered}
  \min_{\theta}\, \sum_{c}\sum_{p \in \mathcal{P}_c} \rho\bigl(\phi(\hat{I}_c(\theta))_p - I_{cp}\bigr) + \sum_{\ell} \rho\bigl(\sqrt{\lambda N}\,\theta_\ell\bigr), \\
\end{gathered}
  \label{eq:light}
\end{equation}
where $I_{cp}$ is input frame $c$ at pixel $p$, $\rho$ is the soft-$L_1$ loss with scale 0.1, $N$ is the number of pixel terms and $\lambda$ a small constant; $\phi$ turns the the sRGB curve into a RGB image. The first term keeps the rendered image close to the input, and the second regularization term keeps the power of each light from changing too much.

\paragraph{Materials.}
The color of each surface is taken from the input frames (\cref{sec:overview}).
We copy the input where a surface is visible and repeat a seen patch where it is hidden.

\textbf{Frames selection.}
For each object $o$, we first select the frame that supplies its texture, favoring views in which $o$ appears large and sharp. Specifically, we take the frame $c$ that maximizes
\begin{equation}
  s(o, c) = A_{oc}\, S_{c}\, Z_{oc},
  \label{eq:tex_score}
\end{equation}
where $A_{oc}$ is the area of $o$ in frame $c$, $S_c$ its sharpness (the variance of the Laplacian of the grayscale frame within the bounding box of $o$), and $Z_{oc}$ the agreement of its depth with the reference.

\textbf{Color sources.}
For walls and floors, \emph{planar completion} warps the largest planar region to a front view by a homography, copies the visible texels with the occluders masked out, and tiles a patch chosen by the appearance agent over the hidden part.
For other objects, the agent picks one of four color sources.
\emph{Box-repeat} warps a clean patch of one flat surface in a frame to a front view, measures its size in meters, and tiles it with this material.
\emph{Camera projection} projects a frame onto the object as its base color and tiles a patch over the hidden part.
\emph{Single color} gives the object a plain color chosen by the agent.
\emph{Material} applies a predefined PBR material, optionally retrieved from Poly Haven~\cite{polyhaven} by CLIP~\cite{clip}.

\textbf{De-lighting and brightness adjustment.}
The tiled and completed textures are copied from the input frames, so the lighting of the input is baked into them.
When the scene is relit, this lighting is applied a second time, so we need to remove it from each such texture $T$.
We approximate the baked-in lighting by the luminance $L$ of the texture after a Gaussian blur $G$: the blur removes the fine pattern of the material and keeps the slow changes of brightness caused by the lights.
We divide the texture by this approximation and multiply it by its mean luminance $\bar{L}$, so that its overall brightness is unchanged:
\begin{equation}
  T'(p) = T(p)\, \frac{\bar{L}}{(G * L)(p)}.
  \label{eq:delight}
\end{equation}

After de-lighting, a texture rendered under the fitted lights matches the frame it was taken from, but it can look too dark or too bright in other views.
We therefore adjust its brightness over all keyframes $\mathcal{K}$ together.
After each texture proposal, deterministic code fits one brightness factor per photo-textured material over $\mathcal{K}$.
The factor scales the diffuse color of the material and is fitted to the input frames in the same way as the light powers.
It is kept only if it lowers the mean LPIPS over the keyframes without lowering the mean CLIP similarity.

\section{Additional experiments}\label{sec:supp_ablations}
\setcounter{topnumber}{1}
This section gives the full light-power solver ablation (\cref{sec:supp_abllight}), tests what X-Ray, the pose solver and the light-power solver add to the full workflow (\cref{sec:supp_ablflow}), shows how the geometry changes over the refinement rounds (\cref{sec:supp_rounds}), compares \ours with a pure agent that runs the whole workflow by itself (\cref{sec:supp_agent}), runs \ours with different agent models (\cref{sec:supp_ablmodel}), and gives the details of the experiments (\cref{sec:supp_ablation}).

\subsection{Ablation: Light-power solver}\label{sec:supp_abllight}
This ablation follows the protocol of \cref{sec:ablfeedback}.

We test whether the light-power solver sets light powers more accurately than the appearance agent.

\emph{Setup.}
We take 48 HARMONY300 scenes and change their lights (\cref{tab:abl_light}).
In the simple cases, the lights stay at their true positions and their powers are changed by up to 20$\times$.
In the complex cases, the lights are moved by 1.5 or 3\,m, and in a quarter of these cases their powers are changed as well.
Each method may change only the light powers, so that the render matches the target again: a separate render of the scene with its true lights.
In \emph{appearance agent}, the agent compares the render with the target and adjusts the powers, in one round or in four; \ours uses the \emph{light-power solver}.
We report LPIPS between the render and the target and the power error, the mean $|\log_2(\text{estimated}/\text{true power})|$ over the lights that visibly affect the target.

\emph{Result.}
In the simple cases, the solver matches the target super well, with an LPIPS of 0.0178 and a power error of 0.03.
More rounds help the appearance agent, but it does not reach the solver: its LPIPS falls from 0.0610 after one round to 0.0263 after four rounds, which is still worse than the solver in all 48 scenes.
Its power error remains 0.47, and the four rounds cost \$0.07 per scene, against no token cost for the solver.
The same holds in the complex cases: four rounds lower the appearance agent's LPIPS from 0.088 to 0.081, but the solver reaches 0.076 and is better in 42 of the 48 scenes.

\begin{table}[t]
\centering\scriptsize
\renewcommand{\arraystretch}{0.9}
\setlength{\tabcolsep}{1.6pt}
\begin{tabular}{@{}lccccc@{}}
\toprule
 & \multicolumn{3}{c}{Simple} & \multicolumn{2}{c}{Complex} \\
\cmidrule(lr){2-4}\cmidrule(l){5-6}
Method & LPIPS$\downarrow$ & Power error$\downarrow$ & Cost (\$)$\downarrow$ & LPIPS$\downarrow$ & Cost (\$)$\downarrow$ \\
\midrule
Appearance agent, 1 round & 0.0610 & 0.96 & 0.02 & 0.0883 & 0.02 \\
Appearance agent, 4 rounds & 0.0263 & 0.47 & 0.07 & 0.0814 & 0.08 \\
Light-power solver (\ours) & \textbf{0.0178} & \textbf{0.03} & \textbf{0.00} & \textbf{0.0757} & \textbf{0.00} \\
\bottomrule
\end{tabular}
\caption{\textbf{Ablation on the light-power solver.}
LPIPS before the fit: 0.253 (Simple) and 0.128 (Complex); 0.0177 with the true lights. Cost: dollars per scene.}
\label{tab:abl_light}
\end{table}

\subsection{Ablation: X-Ray and solvers on whole scenes}\label{sec:supp_ablflow}
\Cref{sec:ablfeedback,sec:ablrefine} and \cref{sec:supp_abllight} test X-Ray, the pose solver and the light-power solver on single injected errors.
Here we test what they add when \ours reconstructs whole scenes.

\emph{Setup.}
We run three versions of geometry refinement on 50 synthetic scenes of HARMONY300, the same as in \cref{sec:supp_agent} (\cref{tab:supp_ablflow}).
The first has neither X-Ray nor the pose solver, the second adds the pose solver, and the third also adds X-Ray, which is the full \ours.
The rest of the workflow is unchanged, and we compare their geometry.
We also run appearance refinement without the light-power solver on the geometry of the full \ours.

\emph{Result.}
Each tool improves the geometry.
The pose solver lowers CD from 0.0390 to 0.0370 and raises F@0.1 from 90.83 to 92.08.
Adding X-Ray lowers CD further to 0.0349 and raises F@0.1 to 93.45.
On the fine F@0.01, X-Ray gains about twice as much as the pose solver: from 21.16 to 22.05, against 20.70 to 21.16.
Without the light-power solver, the renders are worse on every metric: N-CLIP rises from 0.0637 to 0.0712, PL from 0.0207 to 0.0277 and LPIPS from 0.3419 to 0.3664.

\emph{Analysis.}
The pose solver and X-Ray complement each other: the pose solver can only move objects, while X-Ray also shows the agent errors in shape and scale.
Even without both tools, the workflow builds better geometry than a pure agent that runs everything by itself (\cref{sec:supp_agent}).
Part of the gain of \ours thus comes from the workflow, and the rest from X-Ray and the pose solver.
The light-power solver experiment confirms what \cref{sec:supp_abllight} shows: the appearance agent sets light powers less accurately than the solver.

\begin{table}[t]
\centering\scriptsize
\renewcommand{\arraystretch}{0.9}
\setlength{\tabcolsep}{2.4pt}
\begin{tabular}{@{}ccccccccc@{}}
\toprule
 & & & \multicolumn{3}{c}{Geometry} & \multicolumn{3}{c}{Appearance} \\
\cmidrule(lr){4-6}\cmidrule(l){7-9}
X-Ray & Pose & Light & CD$\downarrow$ & F@0.1$\uparrow$ & F@0.01$\uparrow$ & N-CLIP$\downarrow$ & PL$\downarrow$ & LPIPS$\downarrow$ \\
\midrule
 & & \ding{51} & 0.0390 & 90.83 & 20.70 & -- & -- & -- \\
 & \ding{51} & \ding{51} & 0.0370 & 92.08 & 21.16 & -- & -- & -- \\
\ding{51} & \ding{51} & \ding{51} & \textbf{0.0349} & \textbf{93.45} & \textbf{22.05} & \textbf{0.0637} & \textbf{0.0207} & \textbf{0.3419} \\
\ding{51} & \ding{51} & & \textbf{0.0349} & \textbf{93.45} & \textbf{22.05} & 0.0712 & 0.0277 & 0.3664 \\
\bottomrule
\end{tabular}
\caption{\textbf{Ablation on X-Ray and the solvers on whole scenes}, on 50 synthetic scenes of HARMONY300 (single photo).
Pose, Light: the pose solver and the light-power solver. The third row is the full \ours, and the last row uses its geometry. Best in \textbf{bold}.}
\label{tab:supp_ablflow}
\end{table}

\subsection{Geometry over refinement rounds}\label{sec:supp_rounds}
We test how the geometry changes over the refinement rounds.

\emph{Setup.}
We run two refinement rounds on three rooms of the NYC apartment and score the scene after initialization and after each round against Pi3X depth at the held-out frames, as in \cref{sec:nyc} (\cref{tab:supp_rounds}).

\emph{Result.}
Each round improves AbsRel and F@.02 in every room.
Averaged over the rooms, AbsRel falls from 0.066 to 0.056 after round 1 and to 0.048 after round 2, and F@.02 rises from 55.6 to 61.1 and 64.4.
Round 1 adds no objects, while round 2 adds 2 to 43 objects per room.

\emph{Analysis.}
The rounds do different work.
Round 1 corrects the poses and shapes of the objects already in the scene and, on average, gives the larger gain in F@.02.
Round 2 also adds objects that earlier stages missed, mostly small ones, and still improves both metrics; in the Music Bedroom, it raises F@.02 more than round 1, from 61.0 to 67.0.

\begin{table}[t]
\centering\footnotesize
\setlength{\tabcolsep}{5pt}
\begin{tabular}{@{}llrcc@{}}
\toprule
Room & Stage & Objects & AbsRel$\downarrow$ & F@.02$\uparrow$ \\
\midrule
\multirow{3}{*}{Bedroom}        & Initial & 183 & 0.0747 & 49.2 \\
                                & Round 1 & 183 & 0.0532 & 58.7 \\
                                & Round 2 & 200 & \textbf{0.0500} & \textbf{60.3} \\
\midrule
\multirow{3}{*}{Kitchen/Dining} & Initial & 637 & 0.0727 & 58.4 \\
                                & Round 1 & 637 & 0.0663 & 63.6 \\
                                & Round 2 & 680 & \textbf{0.0543} & \textbf{65.8} \\
\midrule
\multirow{3}{*}{Music Bedroom}  & Initial & 160 & 0.0518 & 59.1 \\
                                & Round 1 & 160 & 0.0479 & 61.0 \\
                                & Round 2 & 162 & \textbf{0.0388} & \textbf{67.0} \\
\bottomrule
\end{tabular}
\caption{\textbf{Geometry after each refinement round on the NYC apartment~\cite{zipnerf,smerf}.}
Objects: objects in the scene after each stage.
AbsRel and F@.02 are scored against Pi3X depth at the held-out frames, as in \cref{tab:nyc}.
Best of each room in \textbf{bold}.}
\label{tab:supp_rounds}
\end{table}

\subsection{\ours vs.\ a pure agent}\label{sec:supp_agent}
We compare two ways of running the room reconstruction: a pure agent that runs everything by itself, and the pipeline of \ours.

\emph{Setup.}
We run both on 50 synthetic scenes of HARMONY300 (\cref{tab:supp_agent}).
The \emph{pure agent}, GPT-6 Astra at high effort, receives only the photo and does every step itself: it builds the scene, decides when to render and inspect it, repairs it, and adds lights and materials.
\ours runs the same workflow with its pipeline: GPT-6 Astra is the geometry agent, with at most five refinement rounds, GPT-6.1 Sol is the appearance agent, and deterministic code runs the tools between their decisions.
We report the geometry against the 3D-FRONT ground truth, the render at the input view against the photo, and the model calls, tokens and dollars per scene.

\emph{Result.}
\ours builds better scenes than the pure agent on every metric.
It lowers CD from 0.0413 to 0.0351 and raises F@0.1 from 90.76 to 93.74, F@0.01 from 18.31 to 22.16.
Its renders are closer to the photo: LPIPS falls from 0.387 to 0.334, N-CLIP from 0.0986 to 0.0620, and PL is less than half, 0.0207 against 0.0491.

\ours also costs less than the pure agent.
Over the whole workflow, \ours writes 34\% fewer output tokens, 27.9K against 42.5K, and less than a third of the reasoning tokens, 6.6K against 23.1K.
Its total input, 2.17M tokens, is larger, since the appearance agent reads 1.45M tokens, but these run on the cheaper GPT-6.1 Sol and are mostly cached.
In total, the cost per scene falls by 33\%, from \$3.93 to \$2.63.

\emph{Analysis.}
In \ours, code renders the scene, compares it with the measured depth, prepares the X-Ray images, ranks the queues, and fits object poses and light powers; the agent only receives the results and decides what to change.
The pure agent, in contrast, has to read how each tool works, call it itself, and make more attempts before a step succeeds. This fills the context and costs more tokens, and the agent's guesses are less accurate than the deterministic code.

\begin{table}[t]
\centering\footnotesize
\setlength{\tabcolsep}{4pt}
\begin{tabular}{@{}llcc@{}}
\toprule
 & & Pure agent & \ours \\
\midrule
\multirow{3}{*}{Geometry} & CD$\downarrow$ & 0.0413 & \textbf{0.0351} \\
 & F@0.1$\uparrow$ & 90.76 & \textbf{93.74} \\
 & F@0.01$\uparrow$ & 18.31 & \textbf{22.16} \\
\midrule
\multirow{3}{*}{Appearance} & N-CLIP$\downarrow$ & 0.0986 & \textbf{0.0620} \\
 & PL$\downarrow$ & 0.0491 & \textbf{0.0207} \\
 & LPIPS$\downarrow$ & 0.387 & \textbf{0.334} \\
\midrule
\multirow{3}{*}{Cost} & Input tokens (M)$\downarrow$ & \textbf{1.52} & 2.17 \\
 & Output tokens (K)$\downarrow$ & 42.5 & \textbf{27.9} \\
 & Dollars$\downarrow$ & 3.93 & \textbf{2.63} \\
\bottomrule
\end{tabular}
\caption{\textbf{\ours against a pure agent on HARMONY300 (single photo).}
Means per scene over 50 synthetic scenes.
Input tokens include cached ones. Best in \textbf{bold}.}
\label{tab:supp_agent}\vspace{-3pt}
\end{table}

\subsection{\ours with different agent models}\label{sec:supp_ablmodel}
We test how much \ours depends on the models that run its agents.

\emph{Setup.}
We run the full \ours on the same 50 scenes (\cref{tab:supp_ablmodel}).
By default, GPT-6 Astra is the geometry agent and GPT-6.1 Sol the appearance agent; we also run both agents with GPT-6.1 Sol, or both with Claude Opus 5.5.

\emph{Result.}
The default is best on every metric.
Its CD is 0.0349, against 0.0385 with GPT-6.1 Sol and 0.0388 with Claude Opus 5.5.
Its renders are also closer to the photo: N-CLIP is 0.0637, against 0.0714 and 0.0713, and LPIPS is 0.3419, against 0.3470 and 0.3748.

\emph{Analysis.}
With either other model, \ours still builds better geometry than the pure agent with GPT-6 Astra, with a CD of 0.0385 and 0.0388 against 0.0413.
The gain of the workflow thus does not depend on GPT-6 Astra.

\begin{table}[t]
\centering\scriptsize
\renewcommand{\arraystretch}{0.9}
\setlength{\tabcolsep}{2.4pt}
\begin{tabular}{@{}lcccccc@{}}
\toprule
 & \multicolumn{3}{c}{Geometry} & \multicolumn{3}{c}{Appearance} \\
\cmidrule(lr){2-4}\cmidrule(l){5-7}
Agent models & CD$\downarrow$ & F@0.1$\uparrow$ & F@0.01$\uparrow$ & N-CLIP$\downarrow$ & PL$\downarrow$ & LPIPS$\downarrow$ \\
\midrule
Default (\ours) & \textbf{0.0349} & \textbf{93.45} & \textbf{22.05} & \textbf{0.0637} & \textbf{0.0207} & \textbf{0.3419} \\
GPT-6.1 Sol & 0.0385 & 91.00 & 20.68 & 0.0714 & 0.0214 & 0.3470 \\
Claude Opus 5.5 & 0.0388 & 90.78 & 20.70 & 0.0713 & 0.0227 & 0.3748 \\
\bottomrule
\end{tabular}
\caption{\textbf{\ours with different agent models}, on the 50 HARMONY300 scenes of \cref{tab:supp_agent}.
Default: GPT-6 Astra as the geometry agent and GPT-6.1 Sol as the appearance agent.
The other rows run both agents with one model. Means per scene.}
\label{tab:supp_ablmodel}
\end{table}

\subsection{Experiment details}\label{sec:supp_ablation}
Unless stated otherwise, the geometry agent is GPT-6 Astra and the appearance agent GPT-6.1 Sol, both at high effort, and every variant runs once on the same cases. And here we provide some detailed settings in the ablation experiments.

\paragraph{X-Ray.}
Each case changes one floor-standing object, at least 0.3\,m wide and with at least 80\% of its box in view, in the Cycles render of a saved HARMONY300 reconstruction.
A simple error is a sideways shift by 5, 10 or 20\% of the object's width, a front-back shift by 10 or 20\%, a yaw of 5, 15 or 30$^\circ$, or a scaling by 10 or 25\%.
A complex case replaces the object's mesh by its first-round mesh and adds a pose error (50 cases), or deletes the object (30 cases).
In \emph{find}, a code check, not a judge model, compares the kind and direction of the reported error with the truth.

\paragraph{Frame proposals.}
The ground truth is the finished reconstruction of each LiteReality-Agent room, and its renders at all 59 and 62 recorded cameras form the input video.
Each of the 23 objects has one move case, by 10 or 20\% of its footprint diagonal, and one turn case, by 15 or 30$^\circ$; no pose solver is shown.

\paragraph{Pose solver.}
The 48 images come from eight scenes of the HARMONY300 easy split, six each.
A moved object has a sideways shift by 5, 10 or 20\% of its width, a front-back shift by 10 or 20\%, or a yaw of 5, 15 or 30$^\circ$, and no size error.
Every variant sees the original camera with the exact depth; the solver shifts an object by at most 22\,cm, and the table reports its third round.

\paragraph{Light-power solver.}
The 48 scenes have at most 20\% clipped pixels and 3 to 11 light groups.
Each light group is rendered alone once, and the image for any set of powers is composed linearly from these renders.

\FloatBarrier
\section{Limitations}\label{sec:limitations}
Every object is inspected and repaired on its own, so the cost grows with the number of objects: a room with many small objects, such as the items on a shelf, costs far more than one with a few large pieces of furniture.
Making \ours more token-efficient, especially for small objects, is future work.

\end{document}